\documentclass[11pt]{article}

\usepackage[T1]{fontenc}
\usepackage[utf8]{inputenc}
\usepackage{lmodern}
\usepackage[letterpaper,margin=1.25in]{geometry}
\usepackage{amsmath,amssymb,amsthm}
\usepackage{graphicx}
\usepackage{booktabs}
\usepackage{xcolor}
\usepackage[numbers,sort&compress]{natbib}
\usepackage[colorlinks=true,linkcolor=blue!50!black,citecolor=blue!50!black,urlcolor=blue!50!black]{hyperref}
\usepackage{microtype}

\newtheorem{proposition}{Proposition}

\input{macros.tex}
\newcommand{\naive}{\textsc{Direct}}
\newcommand{\ipcw}{\textsc{Ipcw}}

\newcommand{\floor}{\textsc{Impute+floor}}

\newcommand{\recommended}{\textsc{Ipcw}~$\wedge$ \textsc{Impute+floor}}
\newcommand{\conservative}{\textsc{Ipcw}~$\wedge$ \textsc{Impute+adaptive}}

\newcommand{\logit}{\operatorname{logit}}

\newsavebox{\fitboxbox}
\newcommand{\fitbox}[1]{\sbox{\fitboxbox}{#1}\ifdim\wd\fitboxbox>\linewidth\resizebox{\linewidth}{!}{\usebox{\fitboxbox}}\else\usebox{\fitboxbox}\fi}

\title{When Early Offline Evaluation Rejects Better Conversion Models}
\author{Zhe Dong\\
University of Maine at Presque Isle, Maine, USA}
\date{}

\begin{document}
\maketitle

\begin{abstract}
Conversion-rate models are often compared offline on recent clicks whose conversions are still arriving. Such comparisons favor the model with lower average logits on the pending conversions. On Criteo data with 30-day labels, a network trained with a delayed-feedback loss had the lower mature log loss in all \val{rev-better} development and holdout windows, yet a comparison one day after each window rejected it every time. Inverse probability of censoring weighting and label imputation remove most of this bias, but each fails under conditions found in real data, and their residual error matters more as traffic grows. Using only information available at each decision, a rule that declares a winner only when both corrections agree beyond a bias margin chose wrongly in \val{out-D1strict-seq-R4andR6m-wrong}\% of Criteo comparisons with 7-day labels, and only between nearly tied models, against \val{out-D1strict-seq-R1-wrong}\% for direct comparison. In a 21-week e-commerce replay with 30-day labels, it never chose wrongly and decided \val{replay-saving-vs-wait3testedR6} days sooner on average than an equally safe test on imputed labels after three days. Opposite shifts in conversion rate and delays can still mislead both corrections. Delayed feedback thus changes how such models should be evaluated, not just trained.
\end{abstract}


\section{Introduction}
\label{sec:intro}

Advertising and recommendation platforms retrain their conversion-rate (CVR) models often. Before a new model may enter an online experiment, it usually has to pass an offline screen: the candidate and the production model score the same recent clicks, each model's log loss is computed on these clicks with every click that has not converted counted as a negative, and the model with the lower loss goes forward. The difficulty is that conversions arrive late. A conversion is commonly credited to a click if it occurs within 30 days~\cite{chapelle2014modeling}, so a click's label is complete only a month later, and early on most conversions are still missing: in the Criteo attribution data used in this article, only \val{dI-F-one}\% of eventual conversions are visible one day after the click. A team therefore has two options: wait up to a month before each screening decision, or screen on labels that are still arriving.

\begin{figure}[t]
\centering
\includegraphics[width=0.84\linewidth]{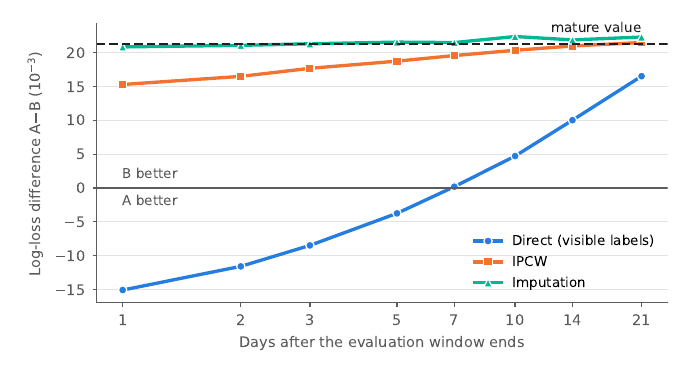}
\caption{One Criteo window (\val{ex-n} clicks): the mean log-loss difference between a neural network trained on visible labels (A) and the same network trained with the delayed feedback model (B), computed on each day after the window from the visible labels and with the two evaluation-time corrections of Section~\ref{sec:corrections}. Positive values favor B. The dashed line is the value once all conversions have arrived.}
\label{fig:example}
\end{figure}

Screening on arriving labels can reverse the decision. Figure~\ref{fig:example} follows one Criteo evaluation window. The same neural network was trained in two ways: on the labels visible at its training cutoff (model~A), and with the delayed feedback model of \citet{chapelle2014modeling}, which accounts for conversions that have not yet arrived (model~B). The predictions of both models on the window's clicks are fixed; what changes from day to day is how many of the window's conversions have arrived. Once all labels are mature, B is better: the loss of A minus the loss of B, averaged over the window's clicks, is $+\val{ex-truth} \times 10^{-3}$. One day after the window closes, the same difference computed on the visible labels is \val{ex-naive-1}${} \times 10^{-3}$, in favor of A, and repeating the comparison on later days first favors B on day~\val{ex-naive-firstright}.

The same reversal occurred in all \val{rev-n} Criteo evaluation windows with 30-day labels: in each, B had the lower mature loss, and the comparison on the labels visible one day after the window chose A. The direction of the error is predictable. Model~A learns too low a conversion rate, because its most recent training clicks still lack many of their conversions, and it therefore assigns lower predictions to the window's clicks, including the clicks whose conversions are still pending. A comparison on visible labels counts those pending conversions as negatives and so rewards the model with the lower predictions on them. A screen run this way would discard the very training method designed to cope with delayed labels.

From an information retrieval perspective, this is evaluation with incomplete labels, a long-standing concern for test collections in which many documents are unjudged~\cite{buckley2004retrieval,yilmaz2006estimating,carterette2006minimal,sakai2007alternatives}. Delayed conversions differ in two ways. First, the logs record only conversion events, so a click becomes a known negative only when its 30 days pass without one. Which labels are missing therefore depends on the labels themselves. Second, the missing labels fill in over time, so the evaluator must also decide when to stop waiting.

The delayed-feedback literature offers two ways to correct the labels. Inverse probability of censoring weighting (IPCW) weights each conversion that has already arrived by the inverse of the probability that an eventual conversion would have arrived by the click's current age~\cite{yasui2020feedback,saito2020dual,robins1992recovery}. Label imputation replaces the label of each unconverted click by the probability that the click will still convert~\cite{wang2023unbiased}. Both were designed to make a training loss unbiased, and the models trained with them are evaluated on test sets with complete labels. Delayed feedback therefore changes not only how conversion models are trained but also how they should be evaluated and selected. Choosing between models with these corrections is a different task: to tell, before the labels are complete, which of two fixed models will have the lower loss on the same clicks. It raises questions that training does not. When does each correction mislead a comparison? Is it just as good to wait a few extra days, or to compare on older traffic whose labels are complete? And how much waiting does protection against a wrong choice cost?

We treat each comparison as a decision made over time. On a few pre-specified days after the evaluation window closes, a decision rule either declares a winner or keeps waiting, so every comparison ends in an early right choice, an early wrong choice, or a wait until the labels are complete. A choice is right if it picks the model with the lower mature log loss on the window's own clicks, whichever practice made it, including direct comparison on visible labels, fixed waiting periods and comparisons on older traffic. The rules use only information available on the day of each decision. We compare 17 pairs of candidate models, eight of them realistic, on two public datasets with contrasting delays: Criteo display advertising, where conversions arrive over days, and REES46 e-commerce, where half of the purchases follow a product view within minutes. The e-commerce data also support a replay of 21 consecutive weeks of screening with 30-day labels.

\begin{itemize}
\item \textbf{Early comparisons favor the model with lower logits on the pending conversions.} On visible labels, the comparison is shifted toward the model with the lower average logit on the conversions that are still pending (Proposition~\ref{prop:naive}), so every wrong choice of a direct comparison favors that model. These logits cannot be seen early. Each model's mean prediction over the window can, and in our data it was a reliable warning sign: a visible-label win for the model with the higher mean prediction was almost never wrong (Section~\ref{sec:naive}).
\item \textbf{More traffic can make a biased comparison more confident.} The sampling error of a corrected comparison shrinks as the window grows, but the error of a correction model fitted on a finite history does not. In simulations in which two models had exactly equal expected loss and all clicks of a Criteo window were used, a test on imputed labels declared a winner in \val{calib-oracle-imp-full}\% of comparisons when the imputation model was exact, but in \val{calib-estimated-imp-full}\% when it was correctly specified and estimated from a finite history. A significance test on a corrected loss is therefore not enough when traffic is large.
\item \textbf{Require both corrections to agree, and imputation to clear a margin.} IPCW fails when delays depend on the features, and imputation when the conversion rate drifts away from the period used to fit it or when a candidate was trained with the same imputation model. Requiring agreement filters out the errors that only one of them makes, and the margin allows for the error of the imputation model. In the 30-day replay, this rule made no wrong choice in \val{out-D2xreplay-ncomp} comparisons. Direct comparison chose wrongly \val{out-D2xreplay-seq-R1-nwrong} times and comparison on month-old mature traffic \val{out-D2xreplay-mature-point-nwrong} times; a test on imputed labels three days after the window was equally safe but \val{replay-saving-vs-wait3testedR6} days slower on average. Imputation with a margin alone was also never wrong there and \val{replay-R6m-faster} days faster; the combination guards against the failures each correction showed in other settings (Section~\ref{sec:res-why}). With the longer delays of the Criteo data (7-day labels), direct comparison chose wrongly in \val{out-D1strict-seq-R1-wrong}\% of comparisons and the rule in \val{out-D1strict-seq-R4andR6m-wrong}\% (a single near tie).
\item \textbf{Opposite shifts in the conversion rate and the delays can mislead both corrections.} The early arrivals then look normal, and both corrections favor the same model. In simulation this misled comparisons between models that differ only in calibration, even when they were far apart, and the rule's one wrong choice in real data occurred under such shifts.
\end{itemize}

Section~\ref{sec:related} reviews related work. Section~\ref{sec:protocol} defines the decision task and the evaluation protocol, and Section~\ref{sec:mechanism} explains the bias, the corrections and the decision rules. Section~\ref{sec:results} reports the outcomes under strict timing, Section~\ref{sec:failure} maps where protection fails, and Section~\ref{sec:discussion} discusses when protection is worth its cost.

\section{Related Work}
\label{sec:related}

\paragraph{Delayed feedback in conversion-rate prediction.}
\citet{chapelle2014modeling} introduced the delayed feedback model, which fits the conversion probability jointly with an exponential delay distribution and treats a click without a conversion as either a non-conversion or a conversion that has not yet arrived. Later work relaxed the parametric delay assumption~\cite{yoshikawa2018nonparametric} and later work addressed delayed feedback in the continuous training of neural networks~\cite{ktena2019addressing,yang2021capturing,gu2021real}. A second line replaces the joint likelihood with losses that are unbiased under delayed labels. Some reweight the observed conversions: \citet{yasui2020feedback} correct the shift between the training and test label distributions by importance weighting, and \citet{saito2020dual} weight each observed conversion by the inverse of an estimated, feature-dependent probability of observing it, learning that probability with the help of the CVR model itself. Others correct the labels: \citet{wang2023unbiased} correct the labels of clicks with no conversion observed yet using an auxiliary model of eventual conversion, and \citet{chen2022asymptotically} combine importance weighting with label correction to reduce the bias caused by fake negatives. \citet{kato2022learning} study learning under an explicit time-window assumption, and \citet{dai2023dually} treat newly observed and duplicated early samples separately in streaming training, because the data distribution shifts quickly. The two corrections studied in this article come from this second line: IPCW from the weighting methods, and imputation from label correction.

Delayed conversions also affect bidding, where they have been handled with constrained Markov decision processes and survival analysis~\cite{zhang2025adapting,zhang2026counteracting}, and delayed labels pose a similar trade-off between bias and variance in other prediction tasks, such as nonpayment~\cite{sarig2025mind}. All of these methods target training or bidding. Where their protocols say so, their experiments evaluate the trained models on test periods whose labels are complete, or, in one case, use the label-corrected loss itself for parameter selection on a validation day~\cite{wang2023unbiased}. This article studies that evaluation step on its own: comparing two given models on the same clicks before their labels are complete, and deciding when the comparison can be trusted. The estimators in Section~\ref{sec:corrections} belong to the same two families as these training losses; what is new is their use for paired comparison and the analysis of when each one misleads a decision.

\paragraph{Evaluation with incomplete labels in information retrieval.}
Pooling-based test collections leave many documents unjudged, and a large body of work asks how evaluation measures behave and how they can be estimated when judgments are incomplete~\cite{buckley2004retrieval,yilmaz2006estimating,carterette2006minimal,sakai2007alternatives}. Delayed conversions share the core difficulty that an unlabeled item is not a negative, but only conversions are confirmed early: a click without one stays unlabeled until its attribution window ends, and the labels fill in over time. Recent work fills the gaps in test collections with relevance predicted by a model~\cite{macavaney2023oneshot}, the counterpart of label imputation. Evaluation under delayed labels has also been studied for data streams~\cite{grzenda2020delayed}, where the focus is on how to measure the predictive performance of an online learner rather than on comparing two fixed models.

\paragraph{Offline evaluation from logged feedback.}
Logged user feedback is biased by the system that produced it, and information retrieval has developed estimators that correct for this when evaluating or training rankers and recommenders: replay estimators for the unbiased offline evaluation of recommendation policies from randomized logs~\cite{li2011unbiased}; and, weighting observations with the inverse of their probability of being observed as IPCW does, unbiased learning to rank from position-biased clicks~\cite{joachims2017unbiased} and estimators for feedback that is missing not at random~\cite{saito2020unbiased}. Delayed conversions also complicate online experiments and the evaluation of bandit policies: \citet{wang2022adaptive} design adaptive experiments for delayed binary outcomes, and \citet{lee2026offline} show that the usual offline checks can mislead the choice of reward and policy for contextual bandits whose conversions are observed weeks later. Our problem shares the reweighting idea of propensity estimators and the paired structure of interleaving, which compares two rankers on the same live traffic~\cite{chapelle2012large}. Here, two fixed predictive models are scored on the same clicks, and the bias comes from time rather than from presentation: every click is logged, and only the labels are incomplete.

\paragraph{Censoring, scoring rules and partial identification.}
A click whose attribution window is still open and whose conversion has not arrived is right-censored: its conversion time, if any, is known only to exceed the time elapsed so far. Inverse probability of censoring weighting is the standard tool for unbiased estimation under censoring~\cite{robins1992recovery} and underlies the estimation of the Brier score for survival models~\cite{graf1999assessment,gerds2006consistent}. These estimators require the censoring mechanism to be known or correctly modeled. Partial identification~\cite{manski2003partial} offers a way around this requirement, and \citet{komiyama2026partial} apply it to model comparison: they bound the difference in integrated Brier score between two survival models over all dependence structures between event and censoring times, and declare one model better only if every difference within these bounds has the same sign. Our bias margin (Section~\ref{sec:floor}) follows the same logic, but instead of the worst case it assumes that the imputation model errs on the pending clicks by at most a small relative amount. Section~\ref{sec:res-outcomes} shows that the worst-case bounds for immature conversion labels are too wide to support early decisions.

\paragraph{Significance and sequential testing.}
Choosing between two systems evaluated on the same topics or clicks calls for a significance test, and IR has a long discussion of which tests are reliable for such paired comparisons~\cite{smucker2007comparison}. With delayed labels, two things change: the test is repeated as labels arrive, and its errors include a systematic component that does not shrink with more data. Group-sequential designs control the error rate of a test that is examined at a few pre-specified times, or looks~\cite{obrien1979multiple,lan1983discrete,jennison2000group}. \citet{hampson2013group} extend them to clinical trials in which responses are observed with a delay, so that patients recruited before a stop continue to report outcomes, and \citet{mukherjee2026evaluating} quantify how much such delays reduce the savings of a group-sequential design. In online experimentation, repeatedly checking an A/B test inflates false positives~\cite{johari2017peeking,kohavi2020trustworthy}. Always-valid inference based on confidence sequences~\cite{howard2021time} and group-sequential designs adapted to large-scale A/B testing~\cite{perini2026peek} address this. \citet{lindon2026design} develop design-based anytime-valid inference for randomized experiments whose outcomes arrive with treatment-dependent delays, and their validity comes from random assignment. Our setting has no randomization: two fixed models score the same clicks, and the target is the loss difference under mature labels. We therefore decide only at the pre-specified looks and use group-sequential boundaries to control the false positives from looking repeatedly; the errors of the corrections themselves are handled separately (Section~\ref{sec:mechanism}).

\section{Decision Task and Evaluation Protocol}
\label{sec:protocol}

\subsection{The decision task}
\label{sec:task}

An evaluation window contains the clicks $i = 1, \dots, n$, with click times $t_i$ and features $x_i$. Two trained models, A and B, assign them conversion probabilities $q_{A,i}$ and $q_{B,i}$. The label $y_i$ indicates whether click $i$ converts within the attribution horizon $H$; for a click that converts, $D_i$ is the delay of its conversion. At calendar time $\tau$ the elapsed time since click $i$ is $e_i(\tau) = \tau - t_i$, and its conversion is visible only if it has already happened: the observed label is $y_i(\tau) = y_i \cdot \mathbb{1}\{D_i \le e_i(\tau)\}$, which is zero for every click that never converts. A decision is scored as right or wrong by the mean difference in log loss on the same clicks once all labels are mature,
\begin{equation}
\Delta = \frac{1}{n} \sum_{i=1}^{n} \bigl(\ell(q_{A,i}, y_i) - \ell(q_{B,i}, y_i)\bigr), \qquad \ell(q, y) = -y \log q - (1-y) \log(1-q),
\label{eq:delta}
\end{equation}
and model A is better if $\Delta < 0$, model B if $\Delta > 0$. The decision rules themselves test the expected value of this difference over clicks from the same population (Section~\ref{sec:looks}).

A rule may decide only at a few pre-specified looks, and at each look it either declares a winner or waits. The looks are $\tau_k = T_W + k$, $k$ days after the window ends at $T_W$, with $k \in \{1, 2, 3, 5, 7, 10, 14, 21\}$; for horizons shorter than 30 days, only the looks with $k < H$ are used. If it is still waiting after the last look, it waits until all labels are mature and then chooses by $\Delta$ itself. Every comparison therefore ends in one of three outcomes: an \emph{early right} decision, an \emph{early wrong} decision, or \emph{waiting until maturity}.

We report the share of each outcome with all comparisons as the denominator, and the mean waiting time in days after the window, counting a wait until maturity as $H$ days. To weigh wrong decisions by what they cost, we also report the \emph{regret}: the mean over comparisons of $|\Delta|$ times the indicator of a wrong decision, that is, the mature log loss per unit (click or product view) given up by choosing the worse model. A difference is called \emph{clear} if its mature-label $z$-statistic is at least 3 in absolute value, and the other comparisons are called near ties; results are also reported separately for the two groups.

\subsection{What is known when}
\label{sec:timing}

\begin{figure}[t]
\centering
\includegraphics[width=\linewidth]{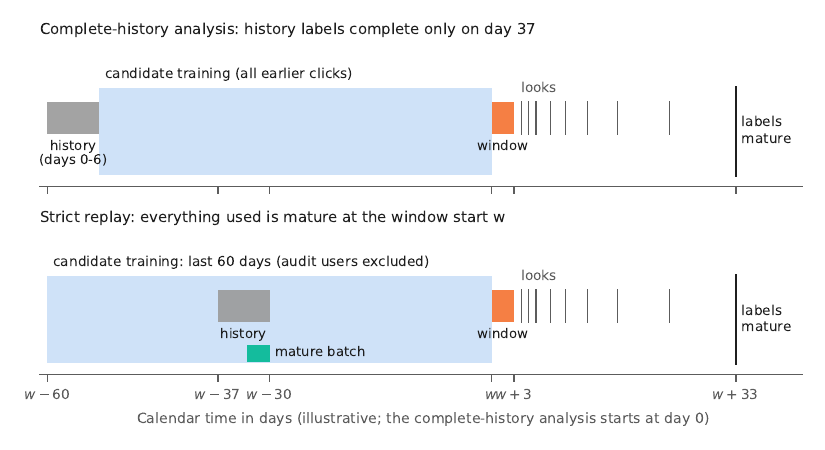}
\caption{What is known when. Top: in the complete-history analysis, the history consists of the clicks of days 0--6 with their complete 30-day labels, which in practice would not be available before day 37. Bottom: in the 30-day replay, the history ends one horizon before the window starts, candidates are trained on the most recent 60 days with labels visible at the window start, and a batch of audit users from the most recent mature days is held out from training to serve a baseline that compares the candidates on mature labels. The 7- and 14-day settings follow the same timing with their shorter horizon and have no mature batch.}
\label{fig:timeline}
\end{figure}

Both corrections of Section~\ref{sec:mechanism} are fitted on a history of past clicks whose labels are complete. With a 30-day horizon, the most recent such clicks are at least a month older than the evaluation window. The two timing designs used in this article differ in which mature labels the corrections may use (Figure~\ref{fig:timeline}).

\paragraph{Complete-history analysis.}
The Criteo data span only 31 days, so at the time of any decision within them, no earlier click would yet have complete 30-day labels. The complete-history analysis therefore fits the corrections on the clicks of days 0--6 with their complete 30-day labels (Figure~\ref{fig:timeline}, top). This removes the month-long lag between the history and the evaluation window, and with it some of the drift a deployment would face. All modeling choices were made on six development windows of this design and then evaluated once on two holdout windows. These are the eight Criteo windows of Section~\ref{sec:intro}, and their results are reported in Section~\ref{sec:history}.

\paragraph{Strict timing.}
The strict designs evaluate decisions as a team would make them. Let $w$ be the day the evaluation window starts. The candidate models and the corrections are fixed on that day: the candidates are trained only on labels visible by then, and the corrections are refitted for each window on the clicks of $[w - H - 7, w - H)$, whose $H$-day labels are complete when the window starts. After the window closes, the comparison is updated at each look only with the window's own conversions as they arrive. We use three strict settings. On the Criteo data, whose 31 days do not allow a mature 30-day history, the label is redefined as conversion within $H = 7$ days. On two months of the e-commerce data, the label is purchase within $H = 14$ days. The third setting, a \emph{replay}, uses seven months of the e-commerce data with the original 30-day label; compared with the 14-day setting, it adds the full horizon, a month-old history and five months of weekly windows.

The replay runs 21 weekly evaluation windows from November 2019 to March 2020. For each window, the history covers the clicks from 37 to 30 days before the window, and the candidate models are trained on the most recent 60 days with the labels visible at the window start; the first four windows have only 37 to 58 earlier days, and their candidates use all of them. For the baseline that compares the candidates on mature traffic (Section~\ref{sec:baselines}), a tenth of the users is held out from candidate training; their clicks from 33 to 30 days before the window form the most recent mature batch. The design of the replay was recorded before it was run: the windows, the rules and baselines, the outcome measures, and a criterion for choosing among three candidate rules.

\subsection{Data}

Table~\ref{tab:data} summarizes the data. \emph{D1} is the Criteo Attribution Modeling for Bidding dataset~\cite{diemert2017attribution}: \val{dI-days} days (days 0--30) of display-advertising clicks with conversion timestamps. Conversions are slow, with a median delay of \val{dI-delay-med} days. The features are the campaign, nine anonymized categorical features and the time since the user's previous click; columns that the provider derived from the conversion are excluded. The provider subsampled the data without disclosing how, so its conversion rate need not match that of a production system.

\emph{D2} is the REES46 multi-category e-commerce log~\cite{kechinov2020rees46}. Here the unit is the first view of a product by a user on a given day, and its label is whether the user buys that product within the horizon after the view. The features are the product category, brand, top-level category, price and the time since the user's previous unit of any product. Purchases follow views quickly, with a median delay of about \val{dII-delay-med-min} minutes. Two months of D2 serve the 14-day strict setting, and also the complete-history analysis, with six development and two holdout windows as for D1. The replay uses \emph{D2x}, 10\% of the users followed for seven months (Table~\ref{tab:data}); its audit users are a tenth of these. In December 2019 the store changed its category taxonomy. To keep the category features consistent across the change, the replay maps each new category identifier to the old one that most of its products had in November, using only the views recorded before each evaluation window (Appendix~\ref{app:replay-sens}).

\begin{table}[t]
\caption{Data. Delay shares are among conversions within 30 days.}
\label{tab:data}
\small
\fitbox{\begin{tabular}{lrrr}
\toprule
 & D1: Criteo attribution & D2: REES46, 2 months & D2x: REES46, 7 months \\
\midrule
Domain & display advertising & e-commerce & e-commerce \\
Unit & click & first daily view of a product & first daily view of a product \\
Units & \val{dI-clicks} & \val{dII-units} (25\% of users) & \val{dIIx-units} (10\% of users) \\
Conversion rate (30 days) & \val{dI-cvr}\% & \val{dII-cvr}\% & \val{dIIx-cvr}\% \\
Median delay & \val{dI-delay-med} days & \val{dII-delay-med-min} minutes & similar to D2 \\
Converted within 1 / 7 / 21 days & \val{dI-F-one} / \val{dI-F-seven} / \val{dI-F-twentyone}\% & \val{dII-F-one} / \val{dII-F-seven} / \val{dII-F-twentyone}\% & \val{dIIx-F-one}\% within 1 day \\
Strict setting & 7-day labels, 5 windows & 14-day labels, 8 windows & 30-day labels, 21 windows \\
Complete-history analysis (Section~\ref{sec:history}) & 6 development + 2 holdout windows & 6 + 2 windows & -- \\
\bottomrule
\end{tabular}}
\end{table}

\subsection{Candidate models and pairs}

Table~\ref{tab:pairs} lists the 17 model pairs. The main results use the eight \emph{realistic} pairs, whose two candidates could both be trained at the cutoff. The other nine pairs are constructed for analysis. Three of them (P3$^\ast$, P3ulc and P6full) include a model trained on full labels, which mature only after the cutoff. The six P5 pairs, also built on a model trained with full labels, are calibration stress tests: the model is compared with a copy whose logit is shifted by a constant, a controlled version of a common update, recalibration. Because a drift in the conversion rate or the delays moves the corrected labels up or down as a whole, these pairs, which differ only in the level of their predictions, show where the decision rules fail (Section~\ref{sec:failure}). Results for all nine constructed pairs are in the appendix.

Gradient-boosted trees use LightGBM~\cite{ke2017lightgbm}. The neural network, implemented in PyTorch~\cite{paszke2019pytorch}, has two hidden layers, and its delayed-feedback variant maximizes the likelihood of \citet{chapelle2014modeling}, with an exponential delay distribution; Appendix~\ref{app:impl} gives the settings.

\begin{table}[t]
\caption{Model pairs. LR: logistic regression; GBM: gradient-boosted trees; DNN: neural network. ``Visible'' labels are those observable at the training cutoff; ``full'' labels are the complete labels of the training clicks, which mature only after the cutoff. The eight realistic pairs (marked $\bullet$) form the main results.}
\label{tab:pairs}
\small
\fitbox{\begin{tabular}{clll p{6.0cm}}
\toprule
 & Pair & Model A & Model B & What the comparison represents \\
\midrule
$\bullet$ & P1 & LR, visible & GBM, visible & Change of model family \\
$\bullet$ & P2 & GBM, older data & GBM, visible & Retraining on fresher data (A uses clicks at least 7 days older than the cutoff) \\
$\bullet$ & P3 & GBM, visible & GBM, soft labels & Imputed soft labels in the style of \citet{wang2023unbiased} \\
 & P3$^\ast$ & GBM, visible & GBM, full labels & Better labels (uses future labels) \\
 & P3ulc & GBM, soft labels & GBM, full labels & Soft labels against full labels (uses future labels) \\
$\bullet$ & P4camp & GBM, visible & GBM without campaign or category & Removing a feature \\
$\bullet$ & P4tslc & GBM, visible & GBM without time since last click & Removing a feature \\
 & P5$\pm s$ & GBM, full labels & same, logit shifted by $\pm s$ & Intercept calibration only, $s \in \{0.05, 0.1, 0.2\}$ \\
$\bullet$ & P6dfm & DNN, visible & DNN, delayed feedback model & Delayed-feedback training method \\
 & P6full & DNN, delayed feedback model & DNN, full labels & Delayed-feedback training against full labels \\
$\bullet$ & P7fam & GBM, visible & DNN, visible & Change of model family \\
$\bullet$ & P7dfm & GBM, soft labels & DNN, delayed feedback model & Two delayed-feedback methods \\
\bottomrule
\end{tabular}}
\end{table}

\subsection{Rules and baselines compared}
\label{sec:baselines}

The decision rules of Section~\ref{sec:mechanism} are compared with practices a team might use instead. \emph{Direct comparison} uses the visible labels with the same looks and the same group-sequential boundaries as the rules (Section~\ref{sec:looks}). \emph{Waiting a fixed number of days} compares the two models after that many days, on the visible or on the imputed labels, and chooses the one with the lower loss. In the replay, \emph{comparison on the most recent mature batch} chooses at once the model with the lower loss on the held-out audit users, whose labels are already complete. Both practices also have a tested variant, which chooses only if the difference is significant at the 5\% level and otherwise waits until maturity. A \emph{worst-case} rule makes no assumption about the pending labels and decides early only if every possible value of these labels points to the same winner.

\subsection{Replicates and statistics}

To study how decisions depend on the amount of traffic, the clicks of each window are split by a hash of the user into 1, 4, 20 or 100 folds, so that comparisons use 100\%, 25\%, 5\% or 1\% of the traffic. Each fold of each window and pair is one comparison, and its truth is $\Delta$ on the same clicks. The standard error of each comparison's loss difference is clustered by user. Comparisons that share a window share its drift, its history and its candidate models, so they are not independent. We therefore report wrong decisions as counts, together with the number of windows that contain at least one of them, which shows whether the errors are concentrated in a few windows.

\section{Why Early Comparisons Mislead, and How to Decide}
\label{sec:mechanism}

\subsection{Who gains from late labels}
\label{sec:naive}

Because log loss is linear in the label, the loss difference on a single click splits into a part that depends on the label and a part that does not:
\begin{equation}
\ell(q_{A,i}, y_i) - \ell(q_{B,i}, y_i) = y_i\, \alpha_i + \beta_i, \qquad \alpha_i = \logit q_{B,i} - \logit q_{A,i}, \quad \beta_i = \log\frac{1 - q_{B,i}}{1 - q_{A,i}}.
\label{eq:decomp}
\end{equation}
The coefficient $\alpha_i$ is the difference in logits, positive when B predicts a higher probability than A. (Any scoring rule for a binary outcome gives a loss difference that is linear in the label; for a regular strictly proper rule, the coefficient of the label is $G'(q_{B,i}) - G'(q_{A,i})$ for a strictly convex function $G$~\cite{gneiting2007strictly}, which has the sign of $q_{B,i} - q_{A,i}$.) Every estimator in this article replaces the mature label by a pseudo-label $\hat y_i$, a value computed from what has been observed, and estimates $\Delta$ by $\hat\Delta = n^{-1} \sum_i (\hat y_i\, \alpha_i + \beta_i)$. The direct comparison uses the visible label, $\hat y_i = y_i(\tau)$, which is zero for every conversion still pending.

\begin{proposition}[Direction of the bias of direct comparison]
\label{prop:naive}
Let $P(\tau) = \{ i : y_i = 1,\ D_i > e_i(\tau)\}$ be the conversions still pending at time $\tau$. Then
\begin{equation}
\hat\Delta^{\mathrm{direct}}(\tau) - \Delta = -\frac{1}{n} \sum_{i \in P(\tau)} \bigl(\logit q_{B,i} - \logit q_{A,i}\bigr).
\label{eq:naivebias}
\end{equation}
The model with the lower average logit on the pending conversions gains: the shift equals the share of pending conversions among the $n$ clicks times the average logit difference on them.
\end{proposition}

\begin{proof}
By \eqref{eq:decomp}, $\hat\Delta^{\mathrm{direct}}(\tau) - \Delta = n^{-1}\sum_i (y_i(\tau) - y_i)\,\alpha_i$, and $y_i(\tau) - y_i = -1$ exactly for $i \in P(\tau)$.
\end{proof}

Because both models are scored on the same clicks, this term is the only way the direct estimate can get the sign of $\Delta$ wrong. Every wrong decision of the direct comparison therefore favors the model with the lower average logit on the pending conversions. This is the reversal of Figure~\ref{fig:example}: model A, trained only on visible labels, predicts lower than model B on that window's clicks, also on those whose conversions are pending. The shift fades as the share of pending conversions falls, at a speed set by the delay distribution.

The predictions are known for every click; what cannot be seen early is which clicks will convert, and therefore the logits on the pending conversions. What can be seen is each model's mean predicted probability over the window, and we checked whether it works as a real-time warning sign. Of the \val{meanpred-high-n} early wins of the direct comparison for the model with the higher mean prediction, only \val{meanpred-high-wrong} turned out wrong (\val{meanpred-high-real-wrong} of \val{meanpred-high-real-n} among realistic pairs); these counts cover every traffic fold, window and pair of all seven settings, that is, the development and holdout windows of both datasets and the three strict settings, including the replay. All other errors came from wins for the model with the lower mean prediction, which among realistic pairs were wrong in \val{meanpred-low-real-min}--\val{meanpred-low-real-max}\% of cases, depending on the setting. When the model with the lower mean prediction wins on visible labels, its win should therefore be checked with a correction before it is acted on.

\subsection{Two corrections and their blind spots}
\label{sec:corrections}

Both corrections estimate the contribution of the conversions still pending, the source of the bias in Proposition~\ref{prop:naive}. Each replaces the visible label by a pseudo-label computed with a model fitted on a history of clicks whose labels are complete. \emph{IPCW} divides each visible conversion by the probability that an eventual conversion would be visible by now, $\hat y_i = y_i(\tau)/F(e_i(\tau))$, where $F$ is the delay distribution of eventual conversions in the history; the conversions that have arrived thus stand in for those still pending. A grouped variant estimates $F$ per campaign or category and shrinks it toward the global distribution.

\emph{Imputation} sets the pseudo-label to 1 for a click whose conversion is visible and, for any other click, to the probability that it will still convert,
\begin{equation}
\hat y_i = y_i(\tau) + \bigl(1 - y_i(\tau)\bigr)\, \mu\bigl(x_i, e_i(\tau)\bigr), \qquad \mu(x, e) = P(y = 1 \mid x,\ D > e),
\label{eq:impute}
\end{equation}
where $D > e$ means that no conversion has arrived by elapsed time $e$. This is the label-corrected loss of \citet{wang2023unbiased}, here used for evaluation. We fit $\mu$ with gradient-boosted trees on history clicks replicated at sampled elapsed times, constrained to decrease in elapsed time.

The two corrections draw on different parts of the history. IPCW uses only its timing, the share of eventual conversions that arrive within a given time. Imputation also depends on the conversion rate, because how many unconverted clicks will still convert depends on how often clicks convert at all. The two therefore fail under different conditions, and the arrivals observed so far offer partial checks of each (Table~\ref{tab:corrections}). The table also lists a third failure of imputation, which we explain next.

\begin{table}[t]
\caption{The two corrections: assumptions, observable diagnostics and blind spots.}
\label{tab:corrections}
\small
\fitbox{\begin{tabular}{p{2.0cm} p{3.6cm} p{3.6cm} p{3.6cm}}
\toprule
 & Assumes & Can be checked by & Fails when \\
\midrule
IPCW & The history delay distribution applies to the window and does not depend on the features & Comparing the estimated total conversions with later arrivals; grouped versus global $F$ & Delays depend on features that separate the two models; delays speed up or slow down \\
Imputation & $\mu$ is calibrated for the window's clicks & Arrivals observed versus expected under the history, $O_k/E_k$ (Section~\ref{sec:adaptive}) & The conversion rate changes; delays change; a candidate was trained with the same $\mu$ \\
Both & -- & Agreement of the two estimates & The conversion rate and the delays shift in opposite directions; feature-dependent delays and a rate change occur together \\
\bottomrule
\end{tabular}}
\end{table}

\paragraph{Imputation favors candidates trained with the same imputation model.}
A candidate trained on soft labels from an imputation model, in the style of \citet{wang2023unbiased} (pairs P3 and P7dfm), should not be evaluated with the same model. Its evaluation pseudo-labels would then come from the model that produced its training targets, and the comparison would be biased in its favor. We split the history users of the Criteo development windows into halves in three different ways, fitted $\mu$ on each half, trained the soft-label candidate with one half's model, and evaluated it with imputed labels from either the same model or the other half's. With the same model, the estimate at the first look was biased toward the soft-label candidate in every case (\val{self-P3-same-fav} against the visible-label model and \val{self-P7dfm-same-fav} against the delayed-feedback network, with median biases of \val{self-P3-same-rel}\% and \val{self-P7dfm-same-rel}\% of the mature difference); with the other half's model, it never was (Appendix Table~\ref{tab:selffavor}). This bias reversed decisions only at low traffic (in up to \val{self-P7dfm-same-wrongone}\% of comparisons at 1\% of the traffic), but it always points the same way. Throughout this article, the imputation models for training and for evaluation are therefore fitted on disjoint halves of the history users.

\subsection{Deciding at pre-specified looks}
\label{sec:looks}

This subsection deals with sampling error; Section~\ref{sec:floor} deals with the errors of the corrections themselves. At each look, an estimator gives a loss difference $\hat\Delta_k$, its standard error $s_k$ clustered by user, and the statistic $Z_k = \hat\Delta_k / s_k$. A rule declares a winner, by the sign of $Z_k$, at the first look at which $|Z_k|$ exceeds a boundary $c_k$, and otherwise waits.

Using $c_k = 1.96$ at every look would inflate the error rate, because the same comparison is tested repeatedly. We therefore use group-sequential boundaries, which are wider at the early looks. They follow the error-spending approach of \citet{lan1983discrete} with O'Brien--Fleming-type spending~\cite{obrien1979multiple} and two-sided $\alpha = 0.05$, and are computed from the canonical joint distribution~\cite{jennison2000group}, under which the correlation between $Z_j$ and $Z_k$, for $j < k$, is the square root of the ratio of the information fraction at look $j$ to that at look $k$. The information fraction at a look is the mean, over the window's clicks, of the probability under the history's delay distribution that an eventual conversion has arrived by the click's age at that look; we compute it on the first window of each setting and use the resulting boundaries for all its windows. It is fixed before any label of the window is seen; on the Criteo data it rises from \val{info-dI-first} at the first look to \val{info-dI-last} at the last. The boundaries control the error only at these pre-specified looks.

Whether the boundaries hold their nominal level depends on the statistics at different looks having this joint distribution. We checked it by simulating comparisons whose answer is known (Appendix~\ref{app:calib}): the simulation keeps the Criteo clicks, users and model scores, draws labels and delays from a known model, and sets the true conversion probabilities so that the two models tie exactly in expectation, so that any declared winner is an error. With the exact delay distribution or the exact imputation model, the unchanged code crossed a boundary in \val{calib-oracle-ipcw-full}\% (IPCW) and \val{calib-oracle-imp-full}\% (imputation) of \val{calib-draws} ties at full traffic, against a nominal 5\%. Its standard errors were within \val{calib-se-ratio-min}--\val{calib-se-ratio-max} times the actual spread of the estimates, and the correlations between looks were within \val{calib-corr-maxdiff} of the canonical values, so in this simulation the joint behavior of the statistics was close to the canonical distribution on which the boundaries rest.

The test targets the expected loss difference, whereas decisions are scored against the mature difference $\Delta$ on the same clicks, the benchmark that can actually be observed. In practice the two differ in sign only near ties: $\Delta$ deviates from its expectation by about the standard error of a fully mature comparison, so clear differences (a mature-label $|z| \ge 3$) keep their sign.

\subsection{A bias margin, and the recommended rule}
\label{sec:floor}

The same simulation shows why a well-calibrated test is not enough. When $\mu$ is correctly specified but estimated from a finite history (here, the other half of the window's users), imputation without a margin crossed a boundary in \val{calib-estimated-imp-full}\% of exact ties at full traffic, almost always in the same direction. IPCW with a delay distribution estimated from the same history crossed in \val{calib-estimated-ipcw-full}\%, somewhat above the nominal level. The estimation error of $\mu$ does not shrink with the traffic in the window, while the standard error does, so with enough traffic even a small miscalibration of a correction pushes the statistic past its boundary at an exact tie.

A bias margin builds this error into the decision threshold. Write $\mu_i = \mu(x_i, e_i(\tau_k))$ and suppose that, for every click with no conversion observed by look $k$, $\mu_i$ is off by at most $\epsilon\,\mu_i$. Each such click contributes its pseudo-label error times $\alpha_i$ to the imputation estimate, so the bias of the estimate is at most $\epsilon\, b_k$ with $b_k = n^{-1}\sum_i |\alpha_i| (1 - y_i(\tau_k))\mu_i$. The rule \floor{} declares a winner only if $|\hat\Delta_k| - \epsilon\, b_k \ge c_k\, s_k$. The bound gives the margin its form, and its size we set empirically. On the development windows, the realized bias of the imputation estimate at looks up to seven days, as a fraction of $b_k$, had a 90th percentile of \val{eps-q90-early}\%. We set $\epsilon = 0.05$, the round value nearest to it. With this margin, the boundary crossings at exact ties fell from \val{calib-estimated-imp-full}\% to \val{calib-estimated-imppfloor-full}\%, and to \val{calib-estimated-ipcwandimppfloor-full}\% for the combined rule defined below.

The worst-case baseline makes no assumption about the pending labels. Every click with no conversion observed by look $k$ may then turn out a conversion or not, and setting each such label to whichever of 0 or 1 lowers, or raises, the loss difference gives the two ends of an interval for $\Delta$ of width $n^{-1}\sum_i |\alpha_i|(1 - y_i(\tau_k))$. This is the worst-case approach of \citet{komiyama2026partial}, adapted to the log loss at a single horizon. The margin narrows this interval: instead of letting each unresolved label take any value, it bounds how far the imputation model's probability for that click can be off. In the terms of partial identification~\cite{manski2003partial}, it is a restricted sensitivity analysis.

The recommended rule exploits the fact that the two corrections fail under different conditions (Table~\ref{tab:corrections}). \recommended{} declares a winner at look $k$ only if IPCW crosses its boundary and \floor{} crosses its margin-adjusted boundary, with the same sign, at the same look. A wrong decision of the combined rule therefore implies that each component crossed in the wrong direction at that look. Valid group-sequential boundaries bound the probability of such a wrong-direction crossing at any look, not only at the first crossing, so the combined rule inherits the error bound of either component whose boundaries are valid; this is the logic of intersection--union tests~\cite{berger1982multiparameter}. The simulations above check the implemented boundaries at exact ties in expected loss. The combined rule can still fail when both corrections err in the same direction, and Section~\ref{sec:failure} shows when that happens.

\subsection{An adaptive margin and the arrival diagnostic}
\label{sec:adaptive}

Comparing, at each look, the number of conversions that have arrived with the number the history predicts shows whether the delays or the conversion rate have drifted. Let $p_i$ be the probability, under a CVR model fitted on the history, that click $i$ converts within the horizon, and $\mu_{ik} = \mu(x_i, e_i(\tau_k))$. The probability of eventual conversion decomposes into the probability $a_{ik}$ of conversion by look $k$ and the probability $(1 - a_{ik})\mu_{ik}$ of conversion after that look, so $p_i = a_{ik} + (1 - a_{ik})\mu_{ik}$ and $a_{ik} = (p_i - \mu_{ik})/(1 - \mu_{ik})$. The history thus predicts $E_k = \sum_i a_{ik}$ arrivals by look $k$, while $O_k = \sum_i y_i(\tau_k)$ are observed. The \emph{arrival ratio} $O_k/E_k$ is a cheap diagnostic that we recommend reporting with every early decision: a ratio well away from one signals that the history no longer describes the window.

A conservative variant of the rule, \conservative, uses the arrivals to widen the margin to $\epsilon_k = \max(0.05, |O_k - E_k| / R_k)$, where $R_k = \sum_i (1 - y_i(\tau_k))\mu_{ik}$ is the number of conversions the imputation still expects; if the history model is calibrated for the window, $E_k - O_k$ estimates the error of $R_k$. Both margins were fixed on the development windows, where they performed almost identically. Under strict timing, the two made the same wrong decisions among realistic pairs (\val{out-D1strict-seq-R4andR6m-nwrong} on the Criteo data, none elsewhere), but the adaptive margin waited much longer: \val{out-D2xreplay-seq-R4andR6ma-day} instead of \val{out-D2xreplay-seq-R4andR6m-day} days on average in the 30-day replay. With 14-day labels, it waited until maturity in \val{out-D2strict-seq-R4andR6ma-wait}\% of the comparisons, against \val{out-D2strict-seq-R4andR6m-wait}\% for the fixed margin. We therefore recommend the fixed margin. The adaptive one remains an option for settings with long delays and visible drift, the case in which Section~\ref{sec:failure} shows it to help.

\subsection{Decisions within subgroups}

Platforms often screen models within a campaign or product category, where the imputation model is less well calibrated: on the Criteo development windows, imputation with the whole-traffic margin decided wrongly in \val{dIdev-sub-R6m-max}\% of the comparisons of its worst pair among the 13 pairs without a neural network. The subgroup version of the recommended rule therefore uses a larger margin, $\epsilon = 0.10$, together with grouped IPCW for delays that differ between groups, both chosen on the development windows. Across all settings, it decided wrongly in at most \val{sub2-worstpair-R5andR6m0.1}\% of the comparisons of any realistic pair; Appendix Table~\ref{tab:subgroup2} gives the rates pooled over pairs.

\section{Results Under Strict Timing}
\label{sec:results}

\subsection{How often each practice chooses right, chooses wrong, or waits}
\label{sec:res-outcomes}

\begin{figure}[t]
\centering
\includegraphics[width=\linewidth]{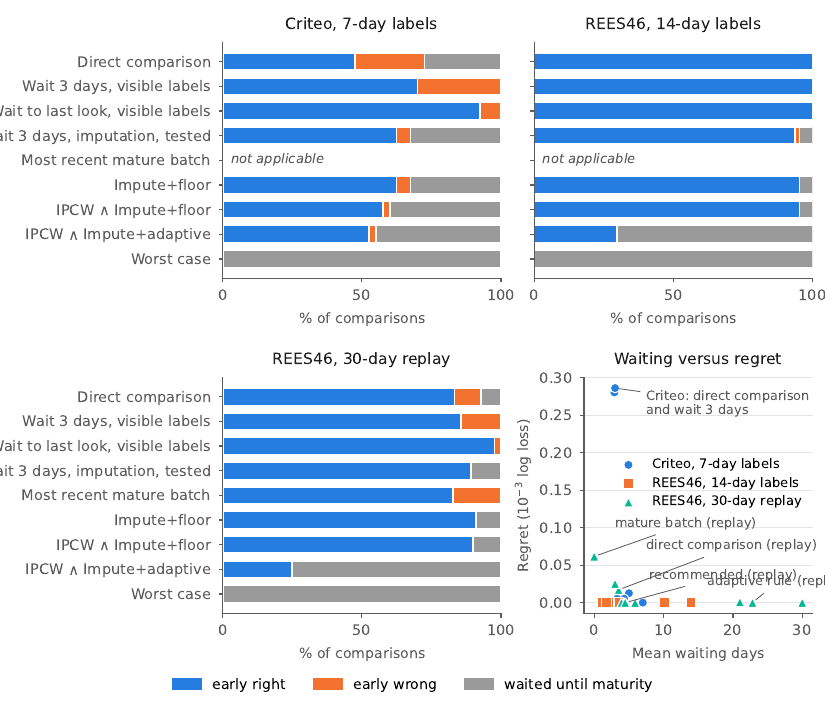}
\caption{Outcomes under strict timing for the eight realistic pairs at full traffic: (a)--(c) shares of early right decisions, early wrong decisions and waiting until maturity; (d) mean waiting days against regret, one point per practice and setting. The mature-batch baseline exists only in the replay.}
\label{fig:outcomes}
\end{figure}

Table~\ref{tab:outcomes} and Figure~\ref{fig:outcomes} show how every comparison of the eight realistic pairs ended at full traffic, for each practice in each strict setting. The settings differ in how many conversions are still pending at the early looks: many on the Criteo data with 7-day labels, few on the e-commerce data, where half of the purchases follow the view within about \val{dII-delay-med-min} minutes. Where many conversions are pending, direct comparison often chooses wrongly, and the recommended rule prevents all but one of these errors (\val{out-D1strict-seq-R4andR6m-nwrong} of \val{out-D1strict-seq-R1-nwrong} remain on the Criteo data) for about one more day of waiting on average; where few are pending, direct comparison is usually right, and the rule costs a day or less. The worst-case rule, which assumes nothing about the pending labels, never decided early in any strict setting: its bounds are too wide while labels are immature.

\begin{table}[t]
\caption{Outcomes under strict timing: eight realistic pairs at full traffic. Columns 2--4 count comparisons (one per pair and window) that ended in an early right decision, an early wrong decision, or waiting until maturity. A window counts as having a wrong decision if any of its eight comparisons was decided wrongly. Mean day counts waiting until maturity as the label horizon. Regret is the mean over all comparisons of $|\Delta|$ times the indicator of a wrong decision, in $10^{-3}$ log loss per unit. The last column counts wrong decisions among comparisons with a clear mature difference ($|z| \ge 3$).}
\label{tab:outcomes}
\footnotesize
\setlength{\tabcolsep}{3pt}
\fitbox{\begin{tabular}{l rrr r r r r}
\toprule
Setting and rule & Early right & Early wrong & Waited & Windows with a wrong decision & Mean day & Regret & Wrong among clear \\
\midrule\addlinespace
\multicolumn{8}{l}{\emph{Criteo attribution, 7-day labels}: 5 windows, 40 comparisons} \\
\quad Direct comparison (sequential) & 19 & 10 & 11 & 5/5 & 2.9 & 0.280 & 8/19 \\
\quad Wait 3 days, visible labels & 28 & 12 & 0 & 5/5 & 3.0 & 0.286 & 8/19 \\
\quad Wait to last look, visible labels & 37 & 3 & 0 & 3/5 & 5.0 & 0.013 & 0/19 \\
\quad Wait 3 days, imputation & 36 & 4 & 0 & 4/5 & 3.0 & 0.011 & 0/19 \\
\quad Wait 3 days, imputation, tested & 25 & 2 & 13 & 2/5 & 4.3 & 0.005 & 0/19 \\
\quad IPCW & 26 & 4 & 10 & 3/5 & 2.9 & 0.087 & 1/19 \\
\quad Imputation, no margin & 29 & 2 & 9 & 2/5 & 2.6 & 0.005 & 0/19 \\
\quad Impute+floor & 25 & 2 & 13 & 2/5 & 3.3 & 0.005 & 0/19 \\
\quad \textbf{IPCW $\wedge$ Impute+floor} & 23 & 1 & 16 & 1/5 & 4.0 & 0.000 & 0/19 \\
\quad IPCW $\wedge$ Impute+adaptive & 21 & 1 & 18 & 1/5 & 4.2 & 0.000 & 0/19 \\
\quad Worst case & 0 & 0 & 40 & 0/5 & 7.0 & 0.000 & 0/19 \\
\addlinespace
\multicolumn{8}{l}{\emph{REES46, 14-day labels}: 8 windows, 64 comparisons} \\
\quad Direct comparison (sequential) & 64 & 0 & 0 & 0/8 & 1.2 & 0.000 & 0/61 \\
\quad Wait 3 days, visible labels & 64 & 0 & 0 & 0/8 & 3.0 & 0.000 & 0/61 \\
\quad Wait to last look, visible labels & 64 & 0 & 0 & 0/8 & 10.0 & 0.000 & 0/61 \\
\quad Wait 3 days, imputation & 61 & 3 & 0 & 2/8 & 3.0 & 0.002 & 0/61 \\
\quad Wait 3 days, imputation, tested & 60 & 1 & 3 & 1/8 & 3.5 & 0.000 & 0/61 \\
\quad IPCW & 61 & 0 & 3 & 0/8 & 1.7 & 0.000 & 0/61 \\
\quad Imputation, no margin & 61 & 1 & 2 & 1/8 & 1.5 & 0.000 & 0/61 \\
\quad Impute+floor & 61 & 0 & 3 & 0/8 & 1.8 & 0.000 & 0/61 \\
\quad \textbf{IPCW $\wedge$ Impute+floor} & 61 & 0 & 3 & 0/8 & 1.8 & 0.000 & 0/61 \\
\quad IPCW $\wedge$ Impute+adaptive & 19 & 0 & 45 & 0/8 & 10.1 & 0.000 & 0/61 \\
\quad Worst case & 0 & 0 & 64 & 0/8 & 14.0 & 0.000 & 0/61 \\
\addlinespace
\multicolumn{8}{l}{\emph{REES46, 30-day labels, 7 months}: 21 windows, 168 comparisons} \\
\quad Direct comparison (sequential) & 140 & 16 & 12 & 13/21 & 3.5 & 0.017 & 7/140 \\
\quad Wait 3 days, visible labels & 144 & 24 & 0 & 16/21 & 3.0 & 0.025 & 8/140 \\
\quad Wait to last look, visible labels & 164 & 4 & 0 & 4/21 & 21.0 & 0.001 & 0/140 \\
\quad Wait 3 days, imputation & 164 & 4 & 0 & 3/21 & 3.0 & 0.001 & 0/140 \\
\quad Wait 3 days, imputation, tested & 150 & 0 & 18 & 0/21 & 5.9 & 0.000 & 0/140 \\
\quad Most recent mature batch & 139 & 29 & 0 & 18/21 & 0.0 & 0.062 & 20/140 \\
\quad Most recent mature batch, tested & 82 & 4 & 82 & 4/21 & 14.6 & 0.008 & 2/140 \\
\quad IPCW & 152 & 2 & 14 & 2/21 & 3.8 & 0.000 & 0/140 \\
\quad Imputation, no margin & 157 & 0 & 11 & 0/21 & 3.4 & 0.000 & 0/140 \\
\quad Impute+floor & 153 & 0 & 15 & 0/21 & 3.9 & 0.000 & 0/140 \\
\quad \textbf{IPCW $\wedge$ Impute+floor} & 151 & 0 & 17 & 0/21 & 4.5 & 0.000 & 0/140 \\
\quad IPCW $\wedge$ Impute+adaptive & 42 & 0 & 126 & 0/21 & 22.8 & 0.000 & 0/140 \\
\quad Worst case & 0 & 0 & 168 & 0/21 & 30.0 & 0.000 & 0/140 \\
\bottomrule
\end{tabular}}
\end{table}

\paragraph{Long delays.}
On the Criteo data, direct comparison decided wrongly in \val{out-D1strict-seq-R1-nwrong} of \val{out-D1strict-ncomp} comparisons (\val{out-D1strict-seq-R1-wrong}\%), including \val{out-D1strict-seq-R1-nwrongclear} of the \val{out-D1strict-seq-R1-nclear} with a clear mature difference. Choosing at a fixed day on visible labels did not solve the problem: three days after the window, \val{out-D1strict-wait3-point-R1-wrong}\% of the choices were wrong, more than with direct comparison, and on day 5, the last look within the 7-day horizon, still \val{out-D1strict-waitlast-point-R1-wrong}\%. The recommended rule decided wrongly in \val{out-D1strict-seq-R4andR6m-nwrong} comparison, between two nearly tied models (Section~\ref{sec:res-failure-real}), and decided after \val{out-D1strict-seq-R4andR6m-day} days on average, against \val{out-D1strict-seq-R1-day} for direct comparison. It waited until maturity in \val{out-D1strict-seq-R4andR6m-wait}\% of comparisons. Imputation with a margin alone erred in \val{out-D1strict-seq-R6m-wrong}\%.

\paragraph{Short delays.}
On the e-commerce data with 14-day labels, direct comparison chose right in all \val{out-D2strict-ncomp} comparisons, after \val{out-D2strict-seq-R1-day} days on average. The recommended rule decided early and correctly in \val{out-D2strict-seq-R4andR6m-nright} comparisons and waited until maturity in the other \val{out-D2strict-seq-R4andR6m-nwait}, so that its mean decision day was \val{out-D2strict-seq-R4andR6m-day} instead of \val{out-D2strict-seq-R1-day}. Choosing on imputed labels three days after the window decided wrongly in \val{out-D2strict-wait3-point-R6-nwrong} comparisons, and its tested variant still in \val{out-D2strict-wait3-tested-R6-nwrong}.

\paragraph{A 30-day replay.}
The replay uses the same e-commerce data, with their fast purchases, but with the full 30-day horizon over 21 weeks. Direct comparison decided wrongly in \val{out-D2xreplay-seq-R1-nwrong} of the \val{out-D2xreplay-ncomp} comparisons (\val{out-D2xreplay-seq-R1-wrong}\%), and these errors were spread over \val{out-D2xreplay-seq-R1-winwrong} of the 21 windows. The recommended rule made no wrong decision: it decided early and correctly in \val{out-D2xreplay-seq-R4andR6m-nright} comparisons and waited until maturity in \val{out-D2xreplay-seq-R4andR6m-nwait}. On average it decided after \val{out-D2xreplay-seq-R4andR6m-day} days, about a day later than direct comparison (\val{out-D2xreplay-seq-R1-day} days). Imputation with a margin alone also made no wrong decision here and was \val{replay-R6m-faster} days faster, while IPCW alone erred in \val{out-D2xreplay-seq-R4-nwrong} comparisons. Section~\ref{sec:res-why} shows where each correction fails on its own.

\subsection{Waiting longer or comparing on mature traffic}
\label{sec:res-simple}

A fixed wait on visible labels helps only if it is long relative to the delays. In the replay, waiting three days still chose wrongly in \val{out-D2xreplay-wait3-point-R1-wrong}\% of comparisons and waiting 21 days in \val{out-D2xreplay-waitlast-point-R1-wrong}\%. The longer Criteo delays show the same in the complete-history analysis with 30-day labels: waiting 14 days still chose wrongly in \val{main-D1dev-wait14-point-R1-wrong}\% of comparisons on the development windows and \val{main-D1holdout-wait14-point-R1-wrong}\% on the holdout.

Combining the wait with a correction gives the strongest simple baseline: three days after the window, compare on imputed labels and choose only if the difference is significant, otherwise wait until maturity. In the replay it made no wrong decision and decided early in \val{out-D2xreplay-wait3-tested-R6-nright} of \val{out-D2xreplay-ncomp} comparisons, after \val{out-D2xreplay-wait3-tested-R6-day} days on average; without the test, the same choice was wrong in \val{out-D2xreplay-wait3-point-R6-nwrong} comparisons. The recommended rule, equally free of wrong decisions, decided \val{replay-saving-vs-wait3testedR6} days sooner on average, and its mean decision day over a week's eight comparisons was earlier in \val{replay-weeks-faster-vs-wait3testedR6} of the 21 weeks. At full traffic, the baseline was also slower than the recommended rule in the two other strict settings, and it made more wrong decisions: \val{out-D1strict-wait3-tested-R6-nwrong} against \val{out-D1strict-seq-R4andR6m-nwrong} on the Criteo data, and \val{out-D2strict-wait3-tested-R6-nwrong} against \val{out-D2strict-seq-R4andR6m-nwrong} with 14-day e-commerce labels (Table~\ref{tab:outcomes}).

The mature-batch baseline compares the candidates at once on the clicks of the held-out audit users from 33 to 30 days before the window, whose labels are already complete; its choice is still scored on the window's own mature labels. It decided wrongly in \val{out-D2xreplay-mature-point-nwrong} of \val{out-D2xreplay-ncomp} comparisons (\val{out-D2xreplay-mature-point-wrong}\%), more often than direct comparison on the fresh window (\val{out-D2xreplay-seq-R1-nwrong}). Its regret, \val{out-D2xreplay-mature-point-regret} in $10^{-3}$ log loss per unit, was the highest of all practices in the replay. The batch differs from the full-traffic comparison on the new window in two ways: it is a month old, and it contains only the audit users, a tenth of the users. As a control, we chose with the same audit users on the new window itself, using their mature labels, and scored this choice against the full-traffic result as before. It disagreed in \val{ctrl-audit-nwrong} of the \val{ctrl-audit-n} comparisons, against \val{out-D2xreplay-mature-point-nwrong} for the month-old batch: a sample of this size causes some disagreement on its own, and the month-old batch disagrees more often. Requiring a significant difference on the mature batch reduced the wrong decisions to \val{out-D2xreplay-mature-tested-wrong}\% but left \val{out-D2xreplay-mature-tested-wait}\% of comparisons waiting until maturity.

\subsection{Months, near ties and traffic}
\label{sec:res-strata}

The errors of direct comparison were spread over the whole replay and were not limited to near ties. By month, it decided wrongly in \val{replay-month-seq-R1-min}--\val{replay-month-seq-R1-max}\% of the replay comparisons, and the recommended rule in none of the five months. Among comparisons with a clear mature difference, direct comparison chose wrongly in \val{out-D1strict-seq-R1-wrongclear}\% on the Criteo data and in \val{out-D2xreplay-seq-R1-wrongclear}\% in the replay (last column of Table~\ref{tab:outcomes}).

With less traffic per comparison, the sequential rules wait more often, because the sampling error dominates and the boundaries are rarely crossed. When each comparison used one of the 20 user folds of its window, that is, 5\% of the replay's traffic, the recommended rule waited until maturity in \val{replay5-seq-R4andR6m-wait}\% of comparisons and direct comparison in \val{replay5-seq-R1-wait}\%. Direct comparison then also rarely chose wrongly (\val{replay5-seq-R1-wrong}\%, against \val{replay5-seq-R4andR6m-wrong}\% for the recommended rule), so the rule protected against little. The three-day test on imputed labels decided slightly sooner than the recommended rule at this traffic, after \val{replay5-wait3-tested-R6-day} against \val{replay5-seq-R4andR6m-day} days on average, and neither made a wrong decision. In the replay, the recommended rule was thus faster than this baseline at full traffic and slower at 5\%.

\subsection{Why both corrections are needed}
\label{sec:res-why}
\label{sec:res-consistency}

Imputation with a margin alone did well in the replay, making no wrong decision and deciding \val{replay-R6m-faster} days sooner than the recommended rule. Its failures show up elsewhere, and so do those of IPCW, because the two corrections fail under different conditions (Table~\ref{tab:corrections}). On the Criteo strict windows, the combination made \val{out-D1strict-seq-R4andR6m-nwrong} wrong decision, against \val{out-D1strict-seq-R4-nwrong} for IPCW alone, \val{out-D1strict-seq-R4-nwrongclear} of them with a clear mature difference, and \val{out-D1strict-seq-R6m-nwrong} for imputation with a margin.

The complete-history analysis (Section~\ref{sec:history}) shows the same pattern more sharply. There the recommended rule made no wrong decision at full traffic on the development or holdout windows of either dataset, for any of the 17 pairs (the development and holdout rows of Tables~\ref{tab:dev}, \ref{tab:holdout} and~\ref{tab:deep}), whereas each component failed among the realistic pairs. On the Criteo data, where delays depend on the features, IPCW decided wrongly in \val{chr-dIdev-R4-nwrong} development and \val{chr-dIho-R4-nwrong} holdout comparisons. On the e-commerce holdout, where the purchase rate was \val{dIIhoXXV-cvr-below}\% below the history, the condition under which imputation fails, imputation with a margin decided wrongly once among the realistic pairs: it favored the delayed-feedback network of pair P6dfm, and in that window the combination waited. The criterion registered before the replay for choosing among three candidate rules could not select any rule with 21 windows (Section~\ref{sec:discussion}); the recommendation rests on this pattern across settings.

\section{Results With a Complete History}
\label{sec:history}

The complete-history analysis is the design on which all modeling choices were made (Section~\ref{sec:timing}). The corrections are fitted on the clicks of days 0--6 with their complete 30-day labels; six development windows were used for every choice, and two holdout windows were evaluated once afterwards. Its history has complete labels that would not yet exist at decision time and lies closer in time to the evaluation windows, so it is less strict than the settings of Section~\ref{sec:results}; in exchange it uses the same 30-day label on both datasets, and its development windows are reported at four traffic levels.

Table~\ref{tab:dev} reports the development windows for the 13 pairs without a neural network, and Table~\ref{tab:holdout} the holdout windows together with the strict settings. Table~\ref{tab:deep} reports the four neural pairs, and Table~\ref{tab:pairs-err} each of the 17 pairs at full traffic. As summarized in Section~\ref{sec:res-why}, the recommended rule made no wrong decision at full traffic in these windows, while each correction alone failed among the realistic pairs.

\begin{table}[tbp]
\caption{Development windows, original 13 pairs: wrong decisions (\%) by traffic share and mean decision day for clear differences.}
\label{tab:dev}
\footnotesize
\setlength{\tabcolsep}{3pt}
\fitbox{\begin{tabular}{l rrrr rr rrrr rr}
\toprule
 & \multicolumn{6}{c}{D1 (Criteo attribution)} & \multicolumn{6}{c}{D2 (REES46)} \\
\cmidrule(lr){2-7}\cmidrule(lr){8-13}
 & \multicolumn{4}{c}{Wrong decisions (\%)} & \multicolumn{2}{c}{Day} & \multicolumn{4}{c}{Wrong decisions (\%)} & \multicolumn{2}{c}{Day} \\
\cmidrule(lr){2-5}\cmidrule(lr){6-7}\cmidrule(lr){8-11}\cmidrule(lr){12-13}
Rule & 100\% & 25\% & 5\% & 1\% & 100\% & 1\% & 100\% & 25\% & 5\% & 1\% & 100\% & 1\% \\
\midrule
Direct & 48.1 & 45.8 & 44.4 & 44.3 & 1.5 & 2.7 & 29.9 & 27.6 & 20.3 & 1.9 & 1.0 & 1.3 \\
IPCW & 6.5 & 4.2 & 0.4 & <0.1 & 1.8 & 5.8 & 1.3 & 0.3 & 0 & 0 & 1.3 & 1.1 \\
IPCW-group & 9.1 & 4.5 & 1.0 & 0.1 & 1.9 & 5.3 & 1.3 & 0.3 & 0 & 0 & 1.5 & 1.1 \\
Impute & 2.6 & 1.3 & 1.0 & 0.5 & 1.2 & 1.2 & 3.9 & 1.9 & 0 & 0 & 1.4 & 1.1 \\
Impute+floor & 0 & 0 & 0 & 0.1 & 3.1 & 1.5 & 1.3 & 0 & 0 & 0 & 1.5 & 1.2 \\
\textbf{IPCW $\wedge$ Impute+floor} & 0 & 0 & 0 & <0.1 & 3.5 & 5.9 & 0 & 0 & 0 & 0 & 1.6 & 1.2 \\
Impute+adaptive & 0 & 0 & 0 & <0.1 & 4.1 & 2.7 & 1.3 & 0 & 0 & 0 & 2.5 & 15.0 \\
IPCW $\wedge$ Impute+adaptive & 0 & 0 & 0 & <0.1 & 4.7 & 6.9 & 0 & 0 & 0 & 0 & 2.5 & 15.0 \\
Worst case & 0 & 0 & 0 & 0 & 26.8 & 24.5 & 0 & 0 & 0 & 0 & 28.1 & 29.8 \\
\bottomrule
\end{tabular}}
\end{table}

\begin{table}[tbp]
\caption{Holdout windows and strict-timing settings (original 13 pairs and the four neural pairs): wrong decisions (\%), worst pair, and mean decision day.}
\label{tab:holdout}
\footnotesize
\setlength{\tabcolsep}{3pt}
\fitbox{\begin{tabular}{l rrr rr rr}
\toprule
 & \multicolumn{5}{c}{Original 13 pairs} & \multicolumn{2}{c}{4 neural pairs} \\
\cmidrule(lr){2-6}\cmidrule(lr){7-8}
 & \multicolumn{3}{c}{Wrong (\%)} & \multicolumn{2}{c}{Day} & Wrong (\%) & Day \\
\cmidrule(lr){2-4}\cmidrule(lr){5-6}\cmidrule(lr){7-7}\cmidrule(lr){8-8}
Setting and rule & 100\% & worst pair & 1\% & 100\% & 1\% & 100\% & 100\% \\
\midrule\addlinespace
\multicolumn{8}{l}{\emph{D1 holdout (30-day labels)}} \\
\quad Direct & 46.2 & 100.0 & 43.1 & 1.0 & 3.0 & 100.0 & 1.0 \\
\quad IPCW & 15.4 & 100.0 & 0.2 & 1.3 & 9.3 & 12.5 & 1.0 \\
\quad Impute+floor & 0 & 0 & <0.1 & 3.1 & 2.7 & 0 & 1.5 \\
\quad \textbf{IPCW $\wedge$ Impute+floor} & 0 & 0 & 0 & 3.5 & 9.7 & 0 & 2.6 \\
\quad Impute+adaptive & 0 & 0 & 0 & 4.2 & 4.8 & 0 & 1.5 \\
\quad IPCW $\wedge$ Impute+adaptive & 0 & 0 & 0 & 4.8 & 11.5 & 0 & 2.6 \\
\quad Worst case & 0 & 0 & 0 & 28.1 & 29.0 & 0 & 30.0 \\
\addlinespace
\multicolumn{8}{l}{\emph{D2 holdout (30-day labels)}} \\
\quad Direct & 19.2 & 100.0 & 1.1 & 1.0 & 1.0 & 0 & 3.3 \\
\quad IPCW & 0 & 0 & 0 & 1.3 & 1.2 & 0 & 4.7 \\
\quad Impute+floor & 7.7 & 50.0 & 0 & 2.3 & 1.3 & 12.5 & 2.7 \\
\quad \textbf{IPCW $\wedge$ Impute+floor} & 0 & 0 & 0 & 2.3 & 1.3 & 0 & 5.0 \\
\quad Impute+adaptive & 0 & 0 & 0 & 11.1 & 20.2 & 0 & 15.5 \\
\quad IPCW $\wedge$ Impute+adaptive & 0 & 0 & 0 & 11.1 & 20.2 & 0 & 15.5 \\
\quad Worst case & 0 & 0 & 0 & 29.6 & 30.0 & 0 & 30.0 \\
\addlinespace
\multicolumn{8}{l}{\emph{D1 strict timing (7-day labels)}} \\
\quad Direct & 41.5 & 100.0 & 33.4 & 1.0 & 2.1 & 35.0 & 1.8 \\
\quad IPCW & 4.6 & 20.0 & 0.2 & 1.2 & 1.5 & 15.0 & 1.3 \\
\quad Impute+floor & 3.1 & 20.0 & <0.1 & 1.3 & 1.4 & 10.0 & 1.5 \\
\quad \textbf{IPCW $\wedge$ Impute+floor} & 1.5 & 20.0 & <0.1 & 1.5 & 1.7 & 5.0 & 1.9 \\
\quad Impute+adaptive & 3.1 & 20.0 & <0.1 & 1.7 & 4.0 & 10.0 & 1.6 \\
\quad IPCW $\wedge$ Impute+adaptive & 1.5 & 20.0 & <0.1 & 1.8 & 4.1 & 5.0 & 2.5 \\
\quad Worst case & 0 & 0 & 0 & 6.7 & 6.8 & 0 & 7.0 \\
\addlinespace
\multicolumn{8}{l}{\emph{D2 strict timing (14-day labels)}} \\
\quad Direct & 7.7 & 37.5 & 0.2 & 1.1 & 1.0 & 0 & 1.5 \\
\quad IPCW & 1.0 & 12.5 & <0.1 & 1.2 & 1.0 & 0 & 1.1 \\
\quad Impute+floor & 1.9 & 25.0 & <0.1 & 1.3 & 1.0 & 0 & 1.3 \\
\quad \textbf{IPCW $\wedge$ Impute+floor} & 0 & 0 & <0.1 & 1.4 & 1.0 & 0 & 1.3 \\
\quad Impute+adaptive & 0 & 0 & 0 & 9.1 & 13.2 & 0 & 10.8 \\
\quad IPCW $\wedge$ Impute+adaptive & 0 & 0 & 0 & 9.1 & 13.2 & 0 & 10.8 \\
\quad Worst case & 0 & 0 & 0 & 13.8 & 14.0 & 0 & 14.0 \\
\bottomrule
\end{tabular}}
\end{table}

\begin{figure}[tbp]
\centering
\includegraphics[width=0.8\linewidth]{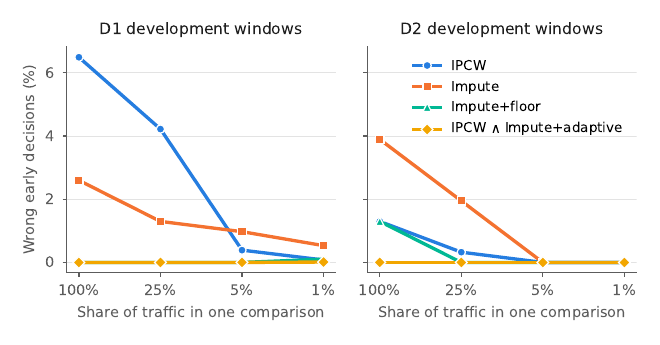}
\caption{Wrong early decisions by the share of traffic in one comparison, development windows, original 13 pairs.}
\label{fig:scale}
\end{figure}

The wrong decisions of the corrections without a margin grow with the traffic in one comparison (Figure~\ref{fig:scale}). The bias of an estimate does not shrink as clicks are added, while its standard error does (Section~\ref{sec:floor}), so a larger comparison is more likely to cross a boundary on the bias alone.

\begin{table}[tbp]
\caption{Wrong decisions (\%) by pair at full traffic, development and holdout windows pooled. Recommended: \recommended. Clear: share of comparisons with a clear mature difference.}
\label{tab:pairs-err}
\footnotesize
\setlength{\tabcolsep}{3pt}
\fitbox{\begin{tabular}{l rrrrr rrrrr}
\toprule
 & \multicolumn{5}{c}{D1} & \multicolumn{5}{c}{D2} \\
\cmidrule(lr){2-6}\cmidrule(lr){7-11}
Pair & \naive & \ipcw & \floor & \textbf{Recommended} & Clear & \naive & \ipcw & \floor & \textbf{Recommended} & Clear \\
\midrule
P1 & 12 & 12 & 0 & 0 & 50 & 0 & 0 & 0 & 0 & 75 \\
P2 & 100 & 0 & 0 & 0 & 100 & 0 & 0 & 0 & 0 & 100 \\
P3 & 100 & 0 & 0 & 0 & 100 & 38 & 0 & 0 & 0 & 62 \\
P3$^\ast$ & 100 & 0 & 0 & 0 & 100 & 62 & 0 & 0 & 0 & 100 \\
P3ulc & 25 & 0 & 0 & 0 & 100 & 0 & 0 & 0 & 0 & 100 \\
P4camp & 0 & 0 & 0 & 0 & 38 & 0 & 0 & 0 & 0 & 75 \\
P4tslc & 0 & 12 & 0 & 0 & 0 & 0 & 0 & 0 & 0 & 100 \\
\addlinespace
P5$-$0.20 & 100 & 12 & 0 & 0 & 100 & 100 & 0 & 0 & 0 & 100 \\
P5$-$0.10 & 100 & 38 & 0 & 0 & 88 & 88 & 0 & 12 & 0 & 38 \\
P5$-$0.05 & 88 & 38 & 0 & 0 & 38 & 62 & 0 & 25 & 0 & 25 \\
P5$+$0.05 & 0 & 0 & 0 & 0 & 75 & 0 & 12 & 0 & 0 & 88 \\
P5$+$0.10 & 0 & 0 & 0 & 0 & 100 & 0 & 0 & 0 & 0 & 88 \\
P5$+$0.20 & 0 & 0 & 0 & 0 & 100 & 0 & 0 & 0 & 0 & 100 \\
\addlinespace
P6dfm & 100 & 25 & 0 & 0 & 100 & 25 & 0 & 12 & 0 & 12 \\
P6full & 100 & 0 & 0 & 0 & 100 & 38 & 0 & 0 & 0 & 88 \\
P7fam & 62 & 12 & 0 & 0 & 75 & 0 & 0 & 0 & 0 & 75 \\
P7dfm & 100 & 0 & 0 & 0 & 100 & 25 & 0 & 0 & 0 & 100 \\
\bottomrule
\end{tabular}}
\end{table}

\begin{table}[tbp]
\caption{The four neural pairs: wrong decisions (\%) at 100\% and 1\% of the traffic and mean decision day at full traffic.}
\label{tab:deep}
\footnotesize
\setlength{\tabcolsep}{3pt}
\fitbox{\begin{tabular}{l rrr rrr rrr rrr}
\toprule
 & \multicolumn{3}{c}{D1 development} & \multicolumn{3}{c}{D2 development} & \multicolumn{3}{c}{D1 holdout} & \multicolumn{3}{c}{D2 holdout} \\
\cmidrule(lr){2-4}\cmidrule(lr){5-7}\cmidrule(lr){8-10}\cmidrule(lr){11-13}
Rule & 100\% & 1\% & Day & 100\% & 1\% & Day & 100\% & 1\% & Day & 100\% & 1\% & Day \\
\midrule
Direct & 87.5 & 70.8 & 1.0 & 29.2 & <0.1 & 2.1 & 100.0 & 70.9 & 1.0 & 0 & 0 & 3.3 \\
IPCW & 8.3 & 0.2 & 1.1 & 0 & 0 & 1.2 & 12.5 & 4.0 & 1.0 & 0 & 0 & 4.7 \\
Impute+floor & 0 & 0 & 1.0 & 0 & 0 & 1.4 & 0 & 0.1 & 1.5 & 12.5 & 0 & 2.7 \\
\textbf{IPCW $\wedge$ Impute+floor} & 0 & 0 & 1.2 & 0 & 0 & 1.4 & 0 & 0 & 2.6 & 0 & 0 & 5.0 \\
Impute+adaptive & 0 & 0 & 1.0 & 0 & 0 & 2.8 & 0 & 0.1 & 1.5 & 0 & 0 & 15.5 \\
IPCW $\wedge$ Impute+adaptive & 0 & 0 & 1.3 & 0 & 0 & 2.8 & 0 & 0 & 2.6 & 0 & 0 & 15.5 \\
\bottomrule
\end{tabular}}
\end{table}

\begin{figure}[tbp]
\centering
\includegraphics[width=\linewidth]{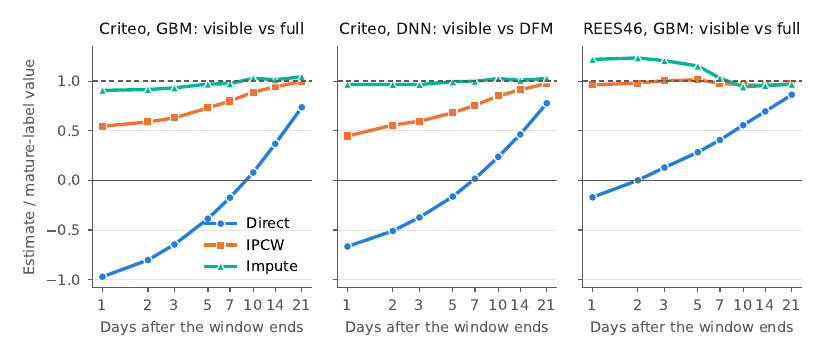}
\caption{Estimate divided by the mature value by look, full traffic, median over development windows: (a) and (c) the gradient-boosting pair trained on visible against full labels on the Criteo (D1) and e-commerce (D2) data, (b) the neural pair of Figure~\ref{fig:example} on the Criteo data. The dashed line marks the mature value.}
\label{fig:bias}
\end{figure}

Figure~\ref{fig:bias} follows each estimate over the looks, relative to the mature value. On the Criteo data, the direct estimate starts with the wrong sign and reaches the mature sign only between days 7 and 10; IPCW starts near half of the mature value and approaches it; imputation stays close to it from the first look. On the e-commerce data, where half of the purchases arrive within minutes, the direct estimate changes sign by day 2. Table~\ref{tab:example} follows the comparison of Figure~\ref{fig:example} look by look, with the estimates, statistics and boundaries at each look.

\begin{table}[tbp]
\caption{The comparison of Figure~\ref{fig:example} look by look. Estimates in $10^{-3}$; positive values favor B. $Z_k^{\mathrm{adj}}$ is the imputation statistic after subtracting the margin ($\epsilon = 0.05$); the arrival ratio $O_k/E_k$ is reported as a diagnostic and does not enter the rule; $c_k$ is the group-sequential boundary, and the last column marks the looks at which both IPCW and imputation cross with the same sign.}
\label{tab:example}
\footnotesize
\fitbox{\begin{tabular}{r rrr rr r r c}
\toprule
Look & \naive & \multicolumn{2}{c}{\ipcw} & \multicolumn{2}{c}{\floor} & Arrivals & Bound & Both \\
\cmidrule(lr){3-4}\cmidrule(lr){5-6}
(days) & $\hat\Delta_k$ & $\hat\Delta_k$ & $Z_k$ & $\hat\Delta_k$ & $Z_k^{\mathrm{adj}}$ & $O_k/E_k$ & $c_k$ & cross \\
\midrule
1 & -15.08 & +15.31 & +28.0 & +20.86 & +90.4 & 0.933 & 2.94 & \checkmark \\
2 & -11.58 & +16.51 & +31.7 & +21.10 & +86.9 & 0.971 & 2.85 & \checkmark \\
3 & -8.48 & +17.70 & +35.2 & +21.33 & +84.0 & 0.997 & 2.76 & \checkmark \\
5 & -3.74 & +18.76 & +39.5 & +21.57 & +79.6 & 1.015 & 2.60 & \checkmark \\
7 & +0.20 & +19.59 & +43.3 & +21.51 & +76.0 & 1.018 & 2.51 & \checkmark \\
10 & +4.73 & +20.36 & +47.5 & +22.40 & +75.3 & 1.045 & 2.41 & \checkmark \\
14 & +10.03 & +21.00 & +52.5 & +21.90 & +70.0 & 1.028 & 2.31 & \checkmark \\
21 & +16.53 & +21.51 & +58.3 & +22.32 & +67.5 & 1.027 & 2.20 & \checkmark \\
\bottomrule
\end{tabular}}
\end{table}

\section{Where Protection Fails}
\label{sec:failure}

\subsection{A real failure}
\label{sec:res-failure-real}

\begin{figure}[t]
\centering
\includegraphics[width=\linewidth]{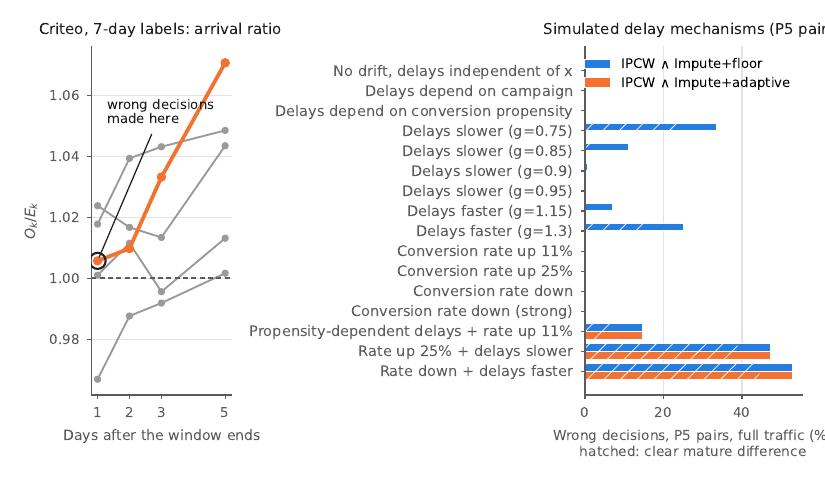}
\caption{Failure boundaries. (a) Arrival ratio $O_k/E_k$ in the five strict Criteo windows; the window in which wrong decisions were made is highlighted, and the circle marks the look at which they were made. (b) Wrong early decisions at full traffic in simulations with resampled delays, for the recommended rule and its adaptive variant, between the pairs that differ only by a logit shift (P5); among the realistic pairs neither rule made a wrong decision. The hatched part counts wrong decisions between models with a clear mature difference.}
\label{fig:failure}
\end{figure}

The recommended rule made one wrong decision among realistic pairs under strict timing (Table~\ref{tab:outcomes}), between two nearly tied models: their mature loss difference was less than 0.2 times its standard error. The decision was made at the first look in the first strict Criteo window, where two drifts acted together. The conversion rate was \val{dIstXIV-cvr-change}\% higher than the history model predicted, so imputation underestimated the conversions still to come and favored the model with lower logits on the unconverted clicks. At the same time, early conversions arrived more slowly than in the history. IPCW divides by the share of conversions that had arrived this early in the history, which was now too high, so it gave the visible conversions too little weight and kept part of the direct comparison's bias, in the same direction. In the arrival counts, the two effects cancelled: one day after the window, the observed arrivals were \val{dIstXIV-oe-1} times the expected number (Figure~\ref{fig:failure}a). The arrival ratio therefore gave no warning, and the imputation estimate cleared its fixed margin. By day 5, after the decision had been made, the ratio had risen to \val{dIstXIV-oe-5}.

\subsection{The simulated failure boundary}

To map the boundary systematically, we kept the Criteo clicks, candidates and mature labels and resampled the conversion delays under 16 mechanisms (Figure~\ref{fig:failure}b and Table~\ref{tab:sim}). Delays of the converting clicks were drawn from the pooled empirical quantile function $Q$ of the data, for the history and the evaluation windows alike. They were independent of the features, dependent on the campaign, or dependent on the conversion propensity ($D = Q(U^{\exp(0.5 z)})$, with $U$ uniform on $(0,1)$ and $z$ the standardized logit of a CVR model). In the evaluation windows they could also run slower or faster than in the history, $Q(U^{g})$ with $g < 1$ or $g > 1$. Changes in the conversion rate were created by thinning the history's conversions (rate up) or non-conversions (rate down), and some scenarios combine these causes. Each window was simulated ten times. The simulation covers all 13 pairs without a neural network; Table~\ref{tab:sim} reports the five realistic pairs among them (P1--P4) separately from the six logit-shift pairs P5.

\begin{table}[tbp]
\caption{Simulations: wrong decisions (\%) at full traffic for the realistic pairs P1--P4 and the logit-shift pairs P5. The two pairs with a model trained on future labels (P3$^\ast$, P3ulc) are not shown.}
\label{tab:sim}
\footnotesize
\setlength{\tabcolsep}{2.5pt}
\fitbox{\begin{tabular}{l rr rr rr rr rr}
\toprule
Scenario & \multicolumn{2}{c}{IPCW} & \multicolumn{2}{c}{Impute+floor} & \multicolumn{2}{c}{Impute+adaptive} & \multicolumn{2}{c}{\textbf{IPCW $\wedge$ Impute+floor}} & \multicolumn{2}{c}{IPCW $\wedge$ Impute+adaptive} \\
\cmidrule(lr){2-3}\cmidrule(lr){4-5}\cmidrule(lr){6-7}\cmidrule(lr){8-9}\cmidrule(lr){10-11}
 & P1--P4 & P5 & P1--P4 & P5 & P1--P4 & P5 & P1--P4 & P5 & P1--P4 & P5 \\
\midrule\addlinespace
\multicolumn{11}{l}{\emph{Delay mechanism}} \\
\quad No drift, delays independent of $x$ & 0 & 0 & 0 & 0 & 0 & 0 & 0 & 0 & 0 & 0 \\
\quad Delays depend on campaign & 0 & 7.2 & 0 & 0 & 0 & 0 & 0 & 0 & 0 & 0 \\
\quad Delays depend on conversion propensity & 6.6 & 11.4 & 0 & 0 & 0 & 0 & 0 & 0 & 0 & 0 \\
\addlinespace
\multicolumn{11}{l}{\emph{Delay timing drift}} \\
\quad Delays slower ($g=0.75$) & 3.4 & 47.2 & 0 & 33.6 & 0 & 0 & 0 & 33.6 & 0 & 0 \\
\quad Delays slower ($g=0.85$) & 0 & 47.2 & 0 & 11.1 & 0 & 0 & 0 & 11.1 & 0 & 0 \\
\quad Delays slower ($g=0.9$) & 0 & 45.0 & 0 & 0.6 & 0 & 0 & 0 & 0.6 & 0 & 0 \\
\quad Delays slower ($g=0.95$) & 0 & 19.2 & 0 & 0 & 0 & 0 & 0 & 0 & 0 & 0 \\
\quad Delays faster ($g=1.15$) & 0 & 52.8 & 0 & 6.9 & 0 & 0 & 0 & 6.9 & 0 & 0 \\
\quad Delays faster ($g=1.3$) & 0 & 52.8 & 0 & 25.0 & 0 & 0 & 0 & 25.0 & 0 & 0 \\
\addlinespace
\multicolumn{11}{l}{\emph{Conversion-rate drift}} \\
\quad Conversion rate up 11\% & 0 & 0 & 0 & 33.6 & 0 & 33.6 & 0 & 0 & 0 & 0 \\
\quad Conversion rate up 25\% & 0 & 0 & 0 & 47.2 & 0 & 39.2 & 0 & 0 & 0 & 0 \\
\quad Conversion rate down & 0 & 0 & 0 & 34.4 & 0 & 7.5 & 0 & 0 & 0 & 0 \\
\quad Conversion rate down (strong) & 0 & 0 & 0 & 52.8 & 0 & 48.9 & 0 & 0 & 0 & 0 \\
\addlinespace
\multicolumn{11}{l}{\emph{Combined drift}} \\
\quad Propensity-dependent delays + rate up 11\% & 6.9 & 14.7 & 0 & 33.3 & 0 & 17.8 & 0 & 14.7 & 0 & 14.7 \\
\quad Rate up 25\% + delays slower & 0 & 47.2 & 0 & 47.2 & 0 & 47.2 & 0 & 47.2 & 0 & 47.2 \\
\quad Rate down + delays faster & 0 & 52.8 & 0 & 52.8 & 0 & 52.8 & 0 & 52.8 & 0 & 52.8 \\
\bottomrule
\end{tabular}}
\end{table} Every wrong decision of the recommended rule was between models that differ only by a shift of the logit (P5), and so was every wrong decision of imputation with a margin under a change in the conversion rate at full traffic. For these pairs $\alpha_i$ is the same constant for every click, so by \eqref{eq:decomp} an error in the average pseudo-label shifts the estimated loss difference by that constant times the error; a drift that moves the corrected labels up or down acts on them in full. Among the five realistic pairs (P1--P4), the recommended rule and imputation with a margin made no wrong decision in any scenario, at full or at 5\% traffic, while IPCW alone decided wrongly in \val{simreal-R4-S2score-err}\% of comparisons when delays depended on the conversion propensity.

First, under a single cause of failure the two corrections protect each other. Delays that depend on the features misled IPCW, also between realistic pairs, but not imputation, and a change in the conversion rate misled imputation with a margin between the P5 pairs but not IPCW; the recommended rule made no wrong decision in these scenarios at full traffic.

Second, a strong change in the speed of conversions can mislead both corrections at once, because both rely on the history's timing. With evaluation delays drawn as $Q(U^{g})$, $g = 0.75$ makes conversions slower than in the history and $g = 1.3$ faster. The recommended rule then decided wrongly in \val{sim2-Dg0.75-R4andR6m-err}\% and \val{sim2-Dg1.3-R4andR6m-err}\% of the comparisons within the P5 pairs. This is the case the adaptive margin was designed for, and it removed these errors entirely. The arrival diagnostic also detects it: the median arrival ratio one day after the window was \val{sim2-Dg0.75-oe1} at $g = 0.75$ and \val{sim2-Dg1.3-oe1} at $g = 1.3$. A practical reading, which we did not evaluate as a rule, is to use the fixed margin by default and switch to the adaptive one when the arrival ratio departs clearly from one.

Third, when the conversion rate and the delays shift in opposite directions, their effects on the early arrivals offset each other, as in the real failure above, and both corrections can be misled. The recommended rule decided wrongly in \val{sim2-Cc0.8pDg0.85-R4andR6m-nwrong} of \val{sim2-Cc0.8pDg0.85-R4andR6m-n} comparisons within the P5 pairs with the rate up by 25\% and delays slower, and in \val{sim2-Cn0.8pDg1.15-R4andR6m-nwrong} of \val{sim2-Cn0.8pDg1.15-R4andR6m-n} with the rate down and delays faster. Most of these errors (\val{sim2-Cc0.8pDg0.85-R4andR6m-nclear} and \val{sim2-Cn0.8pDg1.15-R4andR6m-nclear}) were between models with a clear mature difference: both corrections are biased toward the same model, and the bias can exceed large true differences. The adaptive variant fared no better, because the observed arrivals stay close to the expected ones: the median arrival ratio one day after the window was \val{sim2-Cc0.8pDg0.85-oe1} and \val{sim2-Cn0.8pDg1.15-oe1}. The arrival ratio therefore shares this blind spot; detecting it requires an external signal about the conversion rate, such as a campaign calendar or a change in traffic sources.

\subsection{Conditioning the delay distribution on the features}

Because IPCW fails when delays depend on the features, modeling the delay distribution conditionally on them, $F(e \mid x)$, might seem to repair it. In the complete-history analysis of the Criteo data, we fitted such a model on the same history as the global distribution, with gradient-boosted trees over stacked delay thresholds constrained to be monotone in the elapsed time (Appendix Table~\ref{tab:featF}). On the holdout windows, IPCW decided wrongly in \val{featF-D1-holdout-errR4}\% of full-traffic comparisons with the global distribution and in \val{featF-D1-holdout-err}\% with the conditional one (\val{featF-D1-dev-errR4}\% and \val{featF-D1-dev-err}\% on the development windows). At the first look, the weighted conversions under the conditional model added up to \val{featF-D1-dev-cal} times the number of conversions after maturity on the development windows and \val{featF-D1-holdout-cal} times on the holdout. A conditional delay distribution estimated from the converters of a short history is hard to calibrate, and inverse weighting amplifies its errors: an underestimated arrival probability inflates the weight of every conversion it applies to.

\section{Discussion}
\label{sec:discussion}

\paragraph{What an offline screen should report.}
Delayed feedback changes how conversion models should be evaluated and selected, not only how they are trained. An early screen of conversion models is a decision under incomplete information, and the useful summary of a screening procedure is the distribution of its outcomes: how often it chooses right early, how often it chooses wrong, and how often it waits. A single error rate pooled over settings hides the trade-off between waiting and protection; the mean waiting time, the share of wrong choices and the regret, reported side by side, show it. In our data, this trade-off tracks how many conversions are still pending when the decision is made. On the Criteo data, where only \val{dI-F-one}\% of conversions arrive within a day of the click, direct comparison with 7-day labels chose wrongly in a quarter of the comparisons, and agreement of the two corrections removed all but one of these errors for about one more day of waiting. On the e-commerce data, where \val{dII-F-one}\% of purchases arrive within a day, direct comparison under strict timing erred only in the 30-day replay, in about one comparison in ten, and there the same extra day removed these errors.

\paragraph{Why a significance test is not enough.}
A corrected comparison does not become safer with more traffic, because the error of a correction model estimated from a finite history does not shrink as the window grows (Section~\ref{sec:floor}); hence the margin and the agreement of two corrections in the recommended rule. We expect the same whenever missing labels are filled in by a model fitted elsewhere, for example when missing relevance judgments in a test collection are predicted by a model~\cite{macavaney2023oneshot}: if the filling model has a systematic error, the more queries or clicks are evaluated, the more that error, rather than sampling error, decides close comparisons.

\paragraph{Recommendations.}
\begin{enumerate}
\item Do not screen on visible labels while a substantial share of conversions is still pending; neither a short fixed wait nor older mature traffic is a safe substitute.
\item Treat a visible-label win for the model with the lower mean prediction as unconfirmed until a corrected comparison agrees. In our data, the mean prediction was a useful warning sign for lower logits on the pending conversions.
\item Fit the corrections on the most recent history whose labels are complete. Do not evaluate with the imputation model used to train a candidate; fit the two on disjoint sets of history users.
\item Decide only at pre-specified looks, and declare a winner only when IPCW and imputation cross their boundaries in the same direction at the same look, the imputation boundary widened by a bias margin. Use a larger margin for decisions within campaigns or categories.
\item Report the arrival ratio $O_k/E_k$ with every early decision; when it departs clearly from one, widen the margin or wait.
\item When there is independent evidence that the conversion rate has changed, such as a promotion or a new traffic source, wait for mature labels even if the arrival ratio is close to one, because a simultaneous change in the delays can hide the change from it.
\end{enumerate}

\paragraph{Relation to prior work.}
The two corrections are the evaluation counterparts of training losses for delayed feedback~\cite{saito2020dual,wang2023unbiased}, but using them to select models raises problems that training does not: a correction that is unbiased in expectation can still decide wrongly at high traffic, the correction model used for evaluation must be separate from the one used for training, and the two corrections fail under different conditions. The bias margin narrows the worst-case partial-identification interval of \citet{komiyama2026partial} by bounding the error of the imputation model, and this is what makes early decisions possible: under strict timing, the worst-case rule never decided early (Section~\ref{sec:res-outcomes}). Within the recommended rule, the sequential boundaries address sampling error, and the margin and the agreement of the two corrections address the errors of the corrections themselves.

\paragraph{Limitations.}
Beyond the failure conditions of Section~\ref{sec:failure}, three limitations remain. First, the evidence comes from two public datasets. D1 is subsampled and covers only 31 days, which is why its strict evaluation uses 7-day labels; the 30-day strict evaluation comes from e-commerce data in which we harmonized a change of category taxonomy. Production logs may have stronger seasonality, attribution changes and bot traffic. Second, the candidates are gradient-boosted trees, logistic regression and one neural architecture with one delayed-feedback loss. Third, 21 windows are too few to establish a low error rate for windows in general. None of the 21 replay windows contained a wrong decision of the recommended rule (a window counts as wrong if any of its comparisons was decided wrongly), but a one-sided exact 95\% bound~\cite{clopper1934use} on the share of windows with a wrong decision falls below 5\% only from 59 windows on, so the criterion we registered before the replay, which required such a bound, could select no rule.

\section{Conclusion}
\label{sec:conclusion}

Offline screens of conversion models often run before the conversions have arrived. When many conversions are still pending, such screens systematically prefer the model with lower average logits on those conversions, which can mean rejecting exactly the model trained to handle delayed feedback. Correcting the labels removes most of this bias, but each correction fails under a condition that occurs in practice, and because the error of a correction fitted on a finite history does not shrink with traffic, even a correctly specified correction decided near ties wrongly at high traffic in our simulations. The recommended rule declares a winner only when both corrections cross their boundaries in the same direction, with a margin on the imputation side. Under strict timing it made a single wrong early decision among realistic candidates, between two nearly tied models, and decided about one day later than direct comparison. In the 30-day replay it made no wrong choice, where direct comparison chose wrongly in about one comparison in ten and month-old mature traffic in one in six, and at full traffic it decided sooner than an equally error-free test on imputed labels three days after the window. What remains is a blind spot: when the conversion rate and the speed of conversions shift in opposite directions, their effects cancel in the early arrivals, so a team that knows its conversion rate has moved should wait for mature labels.

\clearpage
\bibliographystyle{plainnat}
\bibliography{references}

@inproceedings{chapelle2014modeling,
  author        = {Olivier Chapelle},
  title         = {Modeling Delayed Feedback in Display Advertising},
  booktitle     = {Proceedings of the 20th ACM SIGKDD International Conference on Knowledge Discovery and Data Mining},
  pages         = {1097--1105},
  year          = {2014},
  doi           = {10.1145/2623330.2623634},
  publisher     = {Association for Computing Machinery},
  address       = {New York, NY, USA}
}

@misc{yoshikawa2018nonparametric,
  author        = {Yuya Yoshikawa and Yusaku Imai},
  title         = {A Nonparametric Delayed Feedback Model for Conversion Rate Prediction},
  year          = {2018},
  howpublished  = {arXiv preprint},
  eprint        = {1802.00255},
  archiveprefix = {arXiv},
  doi           = {10.48550/arXiv.1802.00255}
}

@inproceedings{ktena2019addressing,
  author        = {Sofia Ira Ktena and Alykhan Tejani and Lucas Theis and Pranay Kumar Myana and Deepak Dilipkumar and Ferenc Husz{\'a}r and Steven Yoo and Wenzhe Shi},
  title         = {Addressing Delayed Feedback for Continuous Training with Neural Networks in {CTR} Prediction},
  booktitle     = {Proceedings of the 13th ACM Conference on Recommender Systems},
  pages         = {187--195},
  year          = {2019},
  doi           = {10.1145/3298689.3347002},
  publisher     = {Association for Computing Machinery},
  address       = {New York, NY, USA}
}

@inproceedings{yasui2020feedback,
  author        = {Shota Yasui and Gota Morishita and Komei Fujita and Masashi Shibata},
  title         = {A Feedback Shift Correction in Predicting Conversion Rates under Delayed Feedback},
  booktitle     = {Proceedings of The Web Conference 2020},
  pages         = {2740--2746},
  year          = {2020},
  doi           = {10.1145/3366423.3380032},
  publisher     = {Association for Computing Machinery},
  address       = {New York, NY, USA}
}

@inproceedings{saito2020dual,
  author        = {Yuta Saito and Gota Morishita and Shota Yasui},
  title         = {Dual Learning Algorithm for Delayed Conversions},
  booktitle     = {Proceedings of the 43rd International ACM SIGIR Conference on Research and Development in Information Retrieval},
  year          = {2020},
  doi           = {10.1145/3397271.3401282},
  pages         = {1849--1852},
  publisher     = {Association for Computing Machinery},
  address       = {New York, NY, USA}
}

@inproceedings{yang2021capturing,
  author        = {Jia-Qi Yang and Xiang Li and Shuguang Han and Tao Zhuang and De-Chuan Zhan and Xiaoyi Zeng and Bin Tong},
  title         = {Capturing Delayed Feedback in Conversion Rate Prediction via Elapsed-Time Sampling},
  booktitle     = {Proceedings of the AAAI Conference on Artificial Intelligence},
  volume        = {35},
  pages         = {4582--4589},
  year          = {2021},
  doi           = {10.1609/aaai.v35i5.16587},
  publisher     = {AAAI Press},
  address       = {Palo Alto, CA, USA}
}

@inproceedings{gu2021real,
  author        = {Siyu Gu and Xiang-Rong Sheng and Ying Fan and Guorui Zhou and Xiaoqiang Zhu},
  title         = {Real Negatives Matter: Continuous Training with Real Negatives for Delayed Feedback Modeling},
  booktitle     = {Proceedings of the 27th ACM SIGKDD Conference on Knowledge Discovery and Data Mining},
  pages         = {2890--2898},
  year          = {2021},
  doi           = {10.1145/3447548.3467086},
  publisher     = {Association for Computing Machinery},
  address       = {New York, NY, USA}
}

@inproceedings{kato2022learning,
  title         = {Learning Classifiers under Delayed Feedback with a Time Window Assumption},
  booktitle     = {Proceedings of the 28th ACM SIGKDD Conference on Knowledge Discovery and Data Mining},
  year          = {2022},
  author        = {Shota Yasui and Masahiro Kato},
  pages         = {2286--2295},
  doi           = {10.1145/3534678.3539372},
  publisher     = {Association for Computing Machinery},
  address       = {New York, NY, USA}
}

@inproceedings{wang2023unbiased,
  author        = {Yifan Wang and Peijie Sun and Min Zhang and Qinglin Jia and Jingjie Li and Shaoping Ma},
  title         = {Unbiased Delayed Feedback Label Correction for Conversion Rate Prediction},
  booktitle     = {Proceedings of the 29th ACM SIGKDD Conference on Knowledge Discovery and Data Mining},
  year          = {2023},
  pages         = {2456--2466},
  doi           = {10.1145/3580305.3599536},
  publisher     = {Association for Computing Machinery},
  address       = {New York, NY, USA}
}

@inproceedings{diemert2017attribution,
  author        = {Eustache Diemert and Julien Meynet and Pierre Galland and Damien Lefortier},
  title         = {Attribution Modeling Increases Efficiency of Bidding in Display Advertising},
  booktitle     = {Proceedings of the ADKDD'17},
  year          = {2017},
  pages         = {1--6},
  doi           = {10.1145/3124749.3124752},
  publisher     = {Association for Computing Machinery},
  address       = {New York, NY, USA}
}

@misc{kechinov2020rees46,
  author        = {Michael Kechinov},
  title         = {{eCommerce} Behavior Data from Multi Category Store},
  year          = {2020},
  url           = {https://www.kaggle.com/datasets/mkechinov/ecommerce-behavior-data-from-multi-category-store},
  lastaccessed  = {December 1, 2026},
  howpublished  = {Kaggle dataset (data from the REES46 Marketing Platform, October 2019 to April 2020)}
}

@inproceedings{ke2017lightgbm,
  author    = {Guolin Ke and Qi Meng and Thomas Finley and Taifeng Wang and Wei Chen and Weidong Ma and Qiwei Ye and Tie-Yan Liu},
  title     = {{LightGBM}: A Highly Efficient Gradient Boosting Decision Tree},
  booktitle = {Advances in Neural Information Processing Systems 30},
  pages     = {3146--3154},
  year      = {2017},
  publisher     = {Curran Associates, Inc.},
  address       = {Red Hook, NY, USA}
}

@inproceedings{paszke2019pytorch,
  author    = {Adam Paszke and Sam Gross and Francisco Massa and Adam Lerer and James Bradbury and Gregory Chanan and Trevor Killeen and Zeming Lin and Natalia Gimelshein and Luca Antiga and Alban Desmaison and Andreas K{\"o}pf and Edward Yang and Zachary DeVito and Martin Raison and Alykhan Tejani and Sasank Chilamkurthy and Benoit Steiner and Lu Fang and Junjie Bai and Soumith Chintala},
  title     = {{PyTorch}: An Imperative Style, High-Performance Deep Learning Library},
  booktitle = {Advances in Neural Information Processing Systems 32},
  pages     = {8024--8035},
  year      = {2019},
  publisher     = {Curran Associates, Inc.},
  address       = {Red Hook, NY, USA}
}

@inproceedings{buckley2004retrieval,
  author        = {Chris Buckley and Ellen M. Voorhees},
  title         = {Retrieval Evaluation with Incomplete Information},
  booktitle     = {Proceedings of the 27th Annual International ACM SIGIR Conference on Research and Development in Information Retrieval},
  pages         = {25--32},
  year          = {2004},
  doi           = {10.1145/1008992.1009000},
  publisher     = {Association for Computing Machinery},
  address       = {New York, NY, USA}
}

@inproceedings{yilmaz2006estimating,
  author        = {Emine Yilmaz and Javed A. Aslam},
  title         = {Estimating Average Precision with Incomplete and Imperfect Judgments},
  booktitle     = {Proceedings of the 15th ACM International Conference on Information and Knowledge Management},
  pages         = {102--111},
  year          = {2006},
  doi           = {10.1145/1183614.1183633},
  publisher     = {Association for Computing Machinery},
  address       = {New York, NY, USA}
}

@inproceedings{carterette2006minimal,
  author        = {Ben Carterette and James Allan and Ramesh Sitaraman},
  title         = {Minimal Test Collections for Retrieval Evaluation},
  booktitle     = {Proceedings of the 29th Annual International ACM SIGIR Conference on Research and Development in Information Retrieval},
  pages         = {268--275},
  year          = {2006},
  doi           = {10.1145/1148170.1148219},
  publisher     = {Association for Computing Machinery},
  address       = {New York, NY, USA}
}

@inproceedings{sakai2007alternatives,
  author        = {Tetsuya Sakai},
  title         = {Alternatives to {Bpref}},
  booktitle     = {Proceedings of the 30th Annual International ACM SIGIR Conference on Research and Development in Information Retrieval},
  pages         = {71--78},
  year          = {2007},
  doi           = {10.1145/1277741.1277756},
  publisher     = {Association for Computing Machinery},
  address       = {New York, NY, USA}
}

@article{gneiting2007strictly,
  author  = {Tilmann Gneiting and Adrian E. Raftery},
  title   = {Strictly Proper Scoring Rules, Prediction, and Estimation},
  journal = {Journal of the American Statistical Association},
  volume  = {102},
  number  = {477},
  pages   = {359--378},
  year    = {2007},
  doi       = {10.1198/016214506000001437}
}

@incollection{robins1992recovery,
  author        = {James M. Robins and Andrea Rotnitzky},
  title         = {Recovery of Information and Adjustment for Dependent Censoring Using Surrogate Markers},
  booktitle     = {AIDS Epidemiology: Methodological Issues},
  pages         = {297--331},
  year          = {1992},
  doi           = {10.1007/978-1-4757-1229-2_14},
  editor        = {Nicholas P. Jewell and Klaus Dietz and Vernon T. Farewell},
  publisher     = {Birkh{\"a}user Boston},
  address       = {Boston, MA, USA}
}

@article{graf1999assessment,
  author  = {Erika Graf and Claudia Schmoor and Willi Sauerbrei and Martin Schumacher},
  title   = {Assessment and Comparison of Prognostic Classification Schemes for Survival Data},
  journal = {Statistics in Medicine},
  volume  = {18},
  number  = {17--18},
  pages   = {2529--2545},
  year    = {1999},
  doi       = {10.1002/(sici)1097-0258(19990915/30)18:17/18<2529::aid-sim274>3.0.co;2-5}
}

@article{gerds2006consistent,
  author  = {Thomas A. Gerds and Martin Schumacher},
  title   = {Consistent Estimation of the Expected {Brier} Score in General Survival Models with Right-Censored Event Times},
  journal = {Biometrical Journal},
  volume  = {48},
  number  = {6},
  pages   = {1029--1040},
  year    = {2006},
  doi       = {10.1002/bimj.200610301}
}

@book{manski2003partial,
  author        = {Charles F. Manski},
  title         = {Partial Identification of Probability Distributions},
  publisher     = {Springer},
  year          = {2003},
  doi           = {10.1007/b97478},
  address       = {New York, NY, USA}
}

@misc{komiyama2026partial,
  author        = {Yuji Komiyama and Yasumasa Matsuda},
  title         = {Partial Identification of Survival Prediction Performance under Dependent Right Censoring},
  year          = {2026},
  howpublished  = {arXiv preprint},
  eprint        = {2610.32488},
  archiveprefix = {arXiv},
  doi           = {10.48550/arXiv.2610.32488}
}

@article{obrien1979multiple,
  author  = {Peter C. O'Brien and Thomas R. Fleming},
  title   = {A Multiple Testing Procedure for Clinical Trials},
  journal = {Biometrics},
  volume  = {35},
  number  = {3},
  pages   = {549--556},
  year    = {1979},
  doi       = {10.2307/2530245}
}

@article{lan1983discrete,
  author  = {K. K. Gordon Lan and David L. DeMets},
  title   = {Discrete Sequential Boundaries for Clinical Trials},
  journal = {Biometrika},
  volume  = {70},
  number  = {3},
  pages   = {659--663},
  year    = {1983},
  doi       = {10.2307/2336502}
}

@book{jennison2000group,
  author        = {Christopher Jennison and Bruce W. Turnbull},
  title         = {Group Sequential Methods with Applications to Clinical Trials},
  publisher     = {Chapman \& Hall/CRC},
  year          = {2000},
  address       = {Boca Raton, FL, USA}
}

@article{hampson2013group,
  author  = {Lisa V. Hampson and Christopher Jennison},
  title   = {Group Sequential Tests for Delayed Responses},
  journal = {Journal of the Royal Statistical Society: Series B (Statistical Methodology)},
  volume  = {75},
  number  = {1},
  pages   = {3--54},
  year    = {2013},
  doi     = {10.1111/j.1467-9868.2012.01030.x}
}

@inproceedings{johari2017peeking,
  author        = {Ramesh Johari and Pete Koomen and Leonid Pekelis and David Walsh},
  title         = {Peeking at {A/B} Tests: Why It Matters, and What to Do About It},
  booktitle     = {Proceedings of the 23rd ACM SIGKDD International Conference on Knowledge Discovery and Data Mining},
  pages         = {1517--1525},
  year          = {2017},
  doi           = {10.1145/3097983.3097992},
  publisher     = {Association for Computing Machinery},
  address       = {New York, NY, USA}
}

@article{howard2021time,
  author  = {Steven R. Howard and Aaditya Ramdas and Jon McAuliffe and Jasjeet Sekhon},
  title   = {Time-Uniform, Nonparametric, Nonasymptotic Confidence Sequences},
  journal = {The Annals of Statistics},
  volume  = {49},
  number  = {2},
  pages   = {1055--1080},
  year    = {2021},
  doi       = {10.1214/20-aos1991}
}

@misc{lindon2026design,
  author        = {Michael Lindon and Nathan Kallus},
  title         = {Design-Based Anytime-Valid Inference for Randomized Experiments with Delayed Outcomes and Staggered Entry},
  year          = {2026},
  howpublished  = {arXiv preprint},
  eprint        = {2603.25971},
  archiveprefix = {arXiv},
  doi           = {10.48550/arXiv.2603.25971}
}

@book{kohavi2020trustworthy,
  author        = {Ron Kohavi and Diane Tang and Ya Xu},
  title         = {Trustworthy Online Controlled Experiments: A Practical Guide to {A/B} Testing},
  publisher     = {Cambridge University Press},
  year          = {2020},
  doi           = {10.1017/9781108653985},
  address       = {Cambridge, UK}
}

@article{berger1982multiparameter,
  author  = {Roger L. Berger},
  title   = {Multiparameter Hypothesis Testing and Acceptance Sampling},
  journal = {Technometrics},
  volume  = {24},
  number  = {4},
  pages   = {295--300},
  year    = {1982},
  doi       = {10.2307/1267823}
}

@article{grzenda2020delayed,
  author  = {Maciej Grzenda and Heitor Murilo Gomes and Albert Bifet},
  title   = {Delayed Labelling Evaluation for Data Streams},
  journal = {Data Mining and Knowledge Discovery},
  volume  = {34},
  number  = {5},
  pages   = {1237--1266},
  year    = {2020},
  doi       = {10.1007/s10618-019-00654-y}
}

@article{clopper1934use,
  author  = {C. J. Clopper and E. S. Pearson},
  title   = {The Use of Confidence or Fiducial Limits Illustrated in the Case of the Binomial},
  journal = {Biometrika},
  volume  = {26},
  number  = {4},
  pages   = {404--413},
  year    = {1934},
  doi       = {10.1093/biomet/26.4.404}
}

@inproceedings{li2011unbiased,
  author        = {Lihong Li and Wei Chu and John Langford and Xuanhui Wang},
  title         = {Unbiased Offline Evaluation of Contextual-Bandit-Based News Article Recommendation Algorithms},
  booktitle     = {Proceedings of the Fourth ACM International Conference on Web Search and Data Mining},
  pages         = {297--306},
  year          = {2011},
  doi           = {10.1145/1935826.1935878},
  publisher     = {Association for Computing Machinery},
  address       = {New York, NY, USA}
}

@inproceedings{joachims2017unbiased,
  author        = {Thorsten Joachims and Adith Swaminathan and Tobias Schnabel},
  title         = {Unbiased Learning-to-Rank with Biased Feedback},
  booktitle     = {Proceedings of the Tenth ACM International Conference on Web Search and Data Mining},
  pages         = {781--789},
  year          = {2017},
  doi           = {10.1145/3018661.3018699},
  publisher     = {Association for Computing Machinery},
  address       = {New York, NY, USA}
}

@inproceedings{saito2020unbiased,
  author        = {Yuta Saito and Suguru Yaginuma and Yuta Nishino and Hayato Sakata and Kazuhide Nakata},
  title         = {Unbiased Recommender Learning from Missing-Not-At-Random Implicit Feedback},
  booktitle     = {Proceedings of the 13th International Conference on Web Search and Data Mining},
  pages         = {501--509},
  year          = {2020},
  doi           = {10.1145/3336191.3371783},
  publisher     = {Association for Computing Machinery},
  address       = {New York, NY, USA}
}

@article{chapelle2012large,
  author        = {Olivier Chapelle and Thorsten Joachims and Filip Radlinski and Yisong Yue},
  title         = {Large-Scale Validation and Analysis of Interleaved Search Evaluation},
  journal       = {ACM Transactions on Information Systems},
  volume        = {30},
  number        = {1},
  year          = {2012},
  doi           = {10.1145/2094072.2094078},
  articleno     = {6},
  numpages      = {41}
}

@inproceedings{smucker2007comparison,
  author        = {Mark D. Smucker and James Allan and Ben Carterette},
  title         = {A Comparison of Statistical Significance Tests for Information Retrieval Evaluation},
  booktitle     = {Proceedings of the Sixteenth ACM Conference on Information and Knowledge Management},
  pages         = {623--632},
  year          = {2007},
  doi           = {10.1145/1321440.1321528},
  publisher     = {Association for Computing Machinery},
  address       = {New York, NY, USA}
}

@inproceedings{chen2022asymptotically,
  author        = {Chen, Yu and Jin, Jiaqi and Zhao, Hui and Wang, Pengjie and Liu, Guojun and Xu, Jian and Zheng, Bo},
  title         = {Asymptotically Unbiased Estimation for Delayed Feedback Modeling via Label Correction},
  year          = {2022},
  booktitle     = {Proceedings of the ACM Web Conference 2022},
  pages         = {369--379},
  doi           = {10.1145/3485447.3511965},
  publisher     = {Association for Computing Machinery},
  address       = {New York, NY, USA}
}

@inproceedings{dai2023dually,
  author        = {Dai, Sunhao and Zhou, Yuqi and Xu, Jun and Wen, Ji-Rong},
  title         = {Dually Enhanced Delayed Feedback Modeling for Streaming Conversion Rate Prediction},
  year          = {2023},
  booktitle     = {Proceedings of the 32nd ACM International Conference on Information and Knowledge Management},
  pages         = {390--399},
  doi           = {10.1145/3583780.3614856},
  publisher     = {Association for Computing Machinery},
  address       = {New York, NY, USA}
}

@article{zhang2025adapting,
  author        = {Zhang, Leping and Zhang, Xiao and Wang, Yichao and Li, Xuan and Dong, Zhenhua and Xu, Jun},
  title         = {Adapting Constrained {Markov} Decision Process for {OCPC} Bidding with Delayed Conversions},
  year          = {2025},
  journal       = {ACM Transactions on Information Systems},
  volume        = {43},
  number        = {2},
  publisher     = {Association for Computing Machinery (ACM)},
  doi           = {10.1145/3706420},
  articleno     = {47},
  numpages      = {29}
}

@inproceedings{zhang2026counteracting,
  author        = {Zhang, Leping and He, Chenxuan and Zhang, Xiao and Wang, Yichao and Zhang, Tengxiang and Dong, Zhenhua and Xu, Jun},
  title         = {Counteracting the Delayed Conversions in {OCPC} with Survival Analysis},
  year          = {2026},
  booktitle     = {Proceedings of the Nineteenth ACM International Conference on Web Search and Data Mining},
  pages         = {965--974},
  doi           = {10.1145/3773966.3777995},
  publisher     = {Association for Computing Machinery},
  address       = {New York, NY, USA}
}

@inproceedings{wang2022adaptive,
  author        = {Wang, Zenan and Carrion, Carlos and Lin, Xiliang and Ji, Fuhua and Bao, Yongjun and Yan, Weipeng},
  title         = {Adaptive Experimentation with Delayed Binary Feedback},
  year          = {2022},
  booktitle     = {Proceedings of the ACM Web Conference 2022},
  pages         = {2247--2255},
  doi           = {10.1145/3485447.3512097},
  publisher     = {Association for Computing Machinery},
  address       = {New York, NY, USA}
}

@inproceedings{sarig2025mind,
  author        = {Sarig, Tal and Guy, Ido and Tavory, Ami and Weinsberg, Udi and Ioannidis, Stratis},
  title         = {Mind the Gap: Delayed Label Bias-Variance Tradeoffs in Predicting Likelihood of Nonpayment},
  year          = {2025},
  booktitle     = {Proceedings of the 31st ACM SIGKDD Conference on Knowledge Discovery and Data Mining V.2},
  pages         = {4784--4795},
  doi           = {10.1145/3711896.3737247},
  publisher     = {Association for Computing Machinery},
  address       = {New York, NY, USA}
}

@article{mukherjee2026evaluating,
  author = {Mukherjee, Aritra and Grayling, Michael J. and Wason, James M. S.},
  title = {Evaluating the Impact of Outcome Delay on the Efficiency of Two-Arm Group-Sequential Trials},
  year = {2026},
  journal = {Statistics in Biopharmaceutical Research},
  volume = {18},
  number = {2},
  pages = {314--323},
  publisher = {Informa UK Limited},
  doi = {10.1080/19466315.2025.2565162}
}

@inproceedings{macavaney2023oneshot,
  author        = {MacAvaney, Sean and Soldaini, Luca},
  title         = {One-Shot Labeling for Automatic Relevance Estimation},
  year          = {2023},
  booktitle     = {Proceedings of the 46th International ACM SIGIR Conference on Research and Development in Information Retrieval},
  pages         = {2230--2235},
  doi           = {10.1145/3539618.3592032},
  publisher     = {Association for Computing Machinery},
  address       = {New York, NY, USA}
}

@misc{lee2026offline,
  author        = {Lee, Sang Su and Loganathan, Vineeth and Dash, Shishir and Raghavan, Vijay},
  title         = {When Offline Evaluation Misleads: A Diagnostic Protocol for Reward and Policy Selection in Delayed-Feedback Contextual Bandits},
  year          = {2026},
  howpublished  = {arXiv preprint},
  eprint        = {2608.11560},
  archiveprefix = {arXiv},
  doi           = {10.48550/arXiv.2608.11560}
}

@misc{perini2026peek,
  author        = {Perini, Lorenzo and Garrard, Mia and Friedberg, Rina and Kumar, Rohit and Nassif, Houssam and Zaidi, Abbas and Alcain, Pablo},
  title         = {Let Them Peek: Group Sequential Designs for {A/B} Testing},
  year          = {2026},
  howpublished  = {arXiv preprint},
  eprint        = {2610.27899},
  archiveprefix = {arXiv},
  doi           = {10.48550/arXiv.2610.27899}
}

\appendix
\section{Calibration of the Implemented Test}
\label{app:calib}

We kept the clicks, users and scores of three Criteo development windows (pair P3$^\ast$), drew labels from known probabilities $\pi_i = \lambda q_{A,i} + (1 - \lambda) q_{B,i}$, with $\lambda$ chosen so that the expected loss difference is zero, and drew delays from the pooled delay distribution of the data, independently of the features. The decision code was the production code. In the first variant, the exact delay distribution and the exact imputation probabilities $\pi(1 - F)/(1 - \pi F)$ were used. Each window received 300 draws of labels and delays, \val{calib-draws} ties in total. In the second, the users of each window were split in half; one half received simulated labels from the same model and served as the history from which $F$ and $\mu$ were estimated with the production procedures, and the rule was evaluated on the other half. As in production, the information fractions and boundaries of this variant were computed from the estimated $F$, and $\lambda$ was solved on the evaluated half, so that the evaluated clicks tie exactly in expectation. The two halves were formed with a hash of the user that is independent of the traffic folds. Each window received four simulated histories with 50 evaluation draws each, \val{calib-draws-est} ties in total. Table~\ref{tab:calib} reports how often a boundary was crossed at any look; the nominal two-sided level is 5\%. With exact inputs, the standard errors were \val{calib-se-ratio-min}--\val{calib-se-ratio-max} times the standard deviation of the estimates across draws, and the correlations between the first and later looks were within \val{calib-corr-maxdiff} of $\sqrt{t_1/t_k}$. The standard deviation of the error relative to the realized difference was \val{calib-err-ratio-imp-first} times that of the estimate at the first look and \val{calib-err-ratio-imp-last} times at the last (imputation).

\begin{table}[!htbp]
\caption{Share of exact population ties (\%) in which a boundary was crossed at any look, by traffic share.}
\label{tab:calib}
\small
\fitbox{\begin{tabular}{l rrr rrr}
\toprule
 & \multicolumn{3}{c}{Exact $F$ and $\mu$} & \multicolumn{3}{c}{$F$ and $\mu$ estimated from a finite history} \\
\cmidrule(lr){2-4}\cmidrule(lr){5-7}
Rule & 100\% & 5\% & 1\% & 100\% & 5\% & 1\% \\
\midrule
IPCW & 4.6 & 4.7 & 4.6 & 7.2 & 4.9 & 4.7 \\
Imputation, no margin & 4.6 & 4.5 & 4.5 & 97.8 & 12.4 & 6.3 \\
Impute+floor & 0.1 & 1.6 & 2.4 & 2.7 & 2.6 & 3.3 \\
IPCW $\wedge$ Impute+floor & 0.1 & 1.6 & 2.4 & 1.0 & 2.4 & 3.0 \\
\bottomrule
\end{tabular}}
\end{table}

\section{Subgroups, Delay Models, Shared Imputation Models and Design Sensitivity}
\label{app:more}

This appendix collects the results referred to in the main text that are not needed to follow it. Table~\ref{tab:subgroup2} reports decisions within campaigns and categories (Section~\ref{sec:mechanism}); Table~\ref{tab:featF} reports IPCW with a feature-conditional delay distribution (Section~\ref{sec:failure}); Table~\ref{tab:selffavor} reports the bias of imputation toward a candidate trained with the same imputation model (Section~\ref{sec:corrections}); and Table~\ref{tab:sens} reports the sensitivity of the decisions to the design choices on the Criteo development windows.

\begin{table}[!htbp]
\caption{Decisions within campaigns (D1) or categories (D2, D2x) with at least 50 conversions in the window, realistic pairs. Each cell: wrong decisions (\%) / mean decision day for clear differences. The subgroup version of the recommended rule (IPCW-group $\wedge$ Impute+floor) uses $\epsilon = 0.1$.}
\label{tab:subgroup2}
\footnotesize
\setlength{\tabcolsep}{2.5pt}
\fitbox{\begin{tabular}{l r ccccccc}
\toprule
Setting & Comparisons & Direct & IPCW-group & Impute+floor & \shortstack{Impute+floor\\($\epsilon{=}0.1$)} & \shortstack{\textbf{IPCW-group $\wedge$}\\\textbf{Impute+floor}} & \shortstack{IPCW-group $\wedge$\\Impute+adaptive} & Worst case \\
\midrule
D1 development & 10{,}548 & 26.1 / 6.1 & 1.0 / 6.5 & 0.9 / 2.2 & 0.7 / 2.6 & 0.2 / 7.0 & 0.2 / 7.0 & 0 / 25.0 \\
D2 development & 2{,}277 & 1.4 / 1.8 & <0.1 / 1.1 & 0.4 / 1.2 & 0.2 / 1.3 & <0.1 / 1.4 & <0.1 / 1.7 & 0 / 30.0 \\
D1 holdout & 3{,}352 & 27.3 / 5.3 & 1.4 / 7.0 & 2.4 / 3.2 & 1.8 / 3.8 & 0.3 / 8.2 & 0.3 / 8.5 & 0 / 26.4 \\
D2 holdout & 672 & 2.4 / 1.7 & 0 / 1.2 & 0.1 / 1.5 & 0.1 / 1.6 & 0 / 1.6 & 0 / 2.5 & 0 / 30.0 \\
D1 strict timing & 6{,}304 & 6.9 / 1.9 & 0.7 / 1.7 & 0.7 / 1.8 & 0.4 / 1.9 & 0.2 / 2.2 & 0.2 / 2.7 & 0 / 6.7 \\
D2 strict timing & 2{,}792 & 0.4 / 1.0 & <0.1 / 1.0 & <0.1 / 1.1 & <0.1 / 1.2 & <0.1 / 1.2 & <0.1 / 7.6 & 0 / 14.0 \\
D2x replay & 4{,}216 & 1.0 / 1.7 & <0.1 / 1.4 & 0.2 / 1.4 & 0.1 / 1.5 & <0.1 / 1.7 & 0 / 16.5 & 0 / 30.0 \\
\bottomrule
\end{tabular}}
\end{table}

\begin{table}[!htbp]
\caption{IPCW with a feature-conditional delay distribution $F(e \mid x)$, all 17 pairs, complete-history analysis. IPCW with the global distribution is recomputed here with boundaries from each window's own information fractions, which gives one more wrong decision on the Criteo development windows than in Tables~\ref{tab:dev} and~\ref{tab:deep}.}
\label{tab:featF}
\footnotesize
\fitbox{\begin{tabular}{l rrr rrrr}
\toprule
 & \multicolumn{3}{c}{Estimated / true conversions, day 1} & \multicolumn{4}{c}{Wrong decisions, full traffic (\%)} \\
\cmidrule(lr){2-4}\cmidrule(lr){5-8}
Data & $F(e \mid x)$ & global $F$ & imputation & $F(e \mid x)$ & global $F$ & grouped $F$ & $F(e\mid x) \wedge$ adaptive \\
\midrule
D1 development & 1.12 & 0.99 & 0.98 & 17.8 & 7.9 & 7.9 & 0 \\
D1 holdout & 1.14 & 0.95 & 0.99 & 26.5 & 14.7 & 5.9 & 0 \\
D2 development & 1.06 & 1.03 & 1.04 & 7.9 & 1.0 & 1.0 & 1.0 \\
D2 holdout & 1.06 & 1.03 & 1.05 & 11.8 & 0 & 2.9 & 0 \\
\bottomrule
\end{tabular}}
\end{table}

\begin{table}[!htbp]
\caption{Evaluation with the imputation model used to train the soft-label candidate (``same model'') or with one fitted on the other half of the history users, D1 development windows, three user splits and both orientations (36 cases per row).}
\label{tab:selffavor}
\footnotesize
\fitbox{\begin{tabular}{ll r r rrr}
\toprule
Pair & Evaluated with & \shortstack{Bias toward the soft-label\\model, day 1 (\% of $|\Delta|$)} & \shortstack{Cases\\favoring it} & \multicolumn{3}{c}{Wrong decisions (\%)} \\
\cmidrule(lr){5-7}
 & & & & 100\% & 5\% & 1\% \\
\midrule
P3: GBM visible vs GBM soft labels & same model & +21 & 36/36 & 0 & 0 & 0 \\
 & other half & -8 & 0/36 & 0 & 0 & 0 \\
P7dfm: GBM soft labels vs DNN-DFM & same model & +64 & 36/36 & 0 & 0.7 & 3.4 \\
 & other half & -14 & 0/36 & 0 & 0 & <0.1 \\
\bottomrule
\end{tabular}}
\end{table}

\begin{table}[!htbp]
\caption{Sensitivity to the design on D1 development windows (original 13 pairs): wrong decisions (\%) at 100\% and 1\% traffic and mean decision day for clear differences. IPCW, strict $F$: IPCW with a delay distribution fitted only on conversions visible at the time of the decision.}
\label{tab:sens}
\footnotesize
\setlength{\tabcolsep}{2.5pt}
\fitbox{\begin{tabular}{l rrr rrr rrr rrr}
\toprule
Design & \multicolumn{3}{c}{IPCW} & \multicolumn{3}{c}{IPCW, strict $F$} & \multicolumn{3}{c}{Impute} & \multicolumn{3}{c}{Impute+floor} \\
\cmidrule(lr){2-4}\cmidrule(lr){5-7}\cmidrule(lr){8-10}\cmidrule(lr){11-13}
 & 100\% & 1\% & Day & 100\% & 1\% & Day & 100\% & 1\% & Day & 100\% & 1\% & Day \\
\midrule
Default: looks 1, 2, 3, 5, 7, 10, 14, 21; $\alpha=0.05$; O'Brien--Fleming & 6.5 & <0.1 & 1.8 & 20.8 & 5.2 & 1.6 & 2.6 & 0.5 & 1.2 & 0 & 0.1 & 3.1 \\
Looks 1, 3, 7, 14 & 6.5 & <0.1 & 2.1 & 22.1 & 4.8 & 1.7 & 1.3 & 0.5 & 1.3 & 0 & 0.1 & 3.7 \\
Looks 3, 7, 14, 21 & 3.9 & <0.1 & 4.2 & 19.5 & 3.9 & 3.6 & 0 & 0.3 & 3.3 & 0 & <0.1 & 5.0 \\
Looks 7, 14, 21 & 2.6 & <0.1 & 7.7 & 9.1 & 0.8 & 7.6 & 1.3 & 0.1 & 7.1 & 0 & 0.1 & 8.2 \\
$\alpha = 0.01$ & 5.2 & 0 & 2.4 & 19.5 & 2.9 & 1.6 & 0 & 0.1 & 1.3 & 0 & <0.1 & 3.9 \\
$\alpha = 0.10$ & 7.8 & 0.4 & 1.5 & 22.1 & 6.9 & 1.4 & 2.6 & 0.9 & 1.1 & 0 & 0.2 & 2.9 \\
Pocock-type spending & 7.8 & 0.6 & 1.6 & 22.1 & 7.4 & 1.5 & 2.6 & 1.1 & 1.2 & 0 & 0.3 & 3.1 \\
\bottomrule
\end{tabular}}
\end{table}

\section{The December 2019 Category Change in the Replay}
\label{app:replay-sens}

In December 2019 the store changed its category taxonomy: \val{dIIx-tax-changed}\% of later units carry a category identifier not used before. For the replay, each new identifier is mapped to the old one most of its products had in November, which leaves \val{dIIx-tax-harmonized}\% of later units with a known category; the mapping for each window uses only the views recorded before the window starts. Table~\ref{tab:replay-sens} repeats the replay without the four windows that start in December. Direct comparison decided wrongly in \val{sens-nodec-seq-R1-nwrong} of these comparisons and the mature batch in \val{sens-nodec-mature-point-nwrong}, and no rule with protection made a wrong decision; the protected rules waited somewhat longer on average (\val{sens-nodec-seq-R4andR6m-day} against \val{sens-as-of-seq-R4andR6m-day} days for the recommended rule), because their decisions in December came early.

\begin{table}[!htbp]
\caption{Replay, eight realistic pairs at full traffic: wrong early decisions among all comparisons and mean waiting days, for all 21 windows and without the four windows that start in December.}
\label{tab:replay-sens}
\small
\fitbox{\begin{tabular}{l cc cc}
\toprule
 & \multicolumn{2}{c}{All 21 windows} & \multicolumn{2}{c}{Without the 4 December windows} \\
\cmidrule(lr){2-3} \cmidrule(lr){4-5}
Rule & Wrong & Mean day & Wrong & Mean day \\
\midrule
Direct comparison & 16/168 & 3.5 & 12/136 & 3.7 \\
Wait 3 days, imputation, tested & 0/168 & 5.9 & 0/136 & 6.0 \\
Most recent mature batch & 29/168 & 0.0 & 24/136 & 0.0 \\
Impute+floor & 0/168 & 3.9 & 0/136 & 4.2 \\
\textbf{IPCW $\wedge$ Impute+floor} & 0/168 & 4.5 & 0/136 & 4.9 \\
IPCW $\wedge$ Impute+adaptive & 0/168 & 22.8 & 0/136 & 22.6 \\
\bottomrule
\end{tabular}}
\end{table}

\section{Implementation Details}
\label{app:impl}

Gradient-boosted trees: 300 trees, learning rate 0.05, 63 leaves, at least 200 samples per leaf. Logistic regression: one-hot categories and quantile-binned numeric features. Imputation models: 200 trees, each history click replicated at three elapsed times drawn uniformly from $[0.25, 25 H/30]$ days, monotone decreasing in elapsed time. Grouped delay distributions are shrunk to the global one with a pseudo-count of 200 conversions, and $F$ is bounded below by 0.05. Neural networks: 16-dimensional embeddings (values seen fewer than five times share one index; numeric features binned at 32 training quantiles), hidden layers of 256 and 128 ReLU units, Adam with learning rate $10^{-3}$, batch size 8192, two epochs; in the delayed feedback model the log delay rate is clipped to $[-12, 6]$. Boundaries are computed by Monte Carlo with $2 \times 10^6$ draws. In the replay, the e-commerce data were sampled at 10\% of users; the category taxonomy changed in December 2019 and new identifiers were mapped to the old identifier most of their products had in November. Code to reproduce all results, and a stand-alone tool that applies the recommended rule to a file of click times, conversion times and two score columns, will be released with the article.

\end{document}